%% file: main.tex
\PassOptionsToPackage{table,dvipsnames}{xcolor}
\documentclass{article}
\usepackage{colm2024_conference}

\usepackage[utf8]{inputenc}
\usepackage[T1]{fontenc}
\usepackage{microtype}
\usepackage{amsfonts}
\usepackage{amssymb}
\usepackage{xcolor}
\definecolor{lavender}{RGB}{162, 185, 250}
\definecolor{softlavender}{RGB}{216, 226, 251}
\definecolor{selfevolagent}{RGB}{117, 150, 248}
\usepackage{graphicx}
\usepackage{booktabs}
\usepackage{multirow}
\usepackage{wrapfig}
\usepackage{siunitx}
\usepackage{float}
\usepackage{amsmath}
\usepackage{amsthm}
\usepackage{subcaption}
\usepackage{makecell}
\usepackage{algpseudocode}
\usepackage{algorithm}

\theoremstyle{plain}

\theoremstyle{definition}

\theoremstyle{remark}

\usepackage{enumitem}
\usepackage{pifont}
\usepackage[edges]{forest}
\usepackage{tikz}
\usetikzlibrary{
  arrows.meta,
  positioning,
  calc,
  shapes.symbols,
  shapes.geometric,
  shapes.misc,
  fit,
  backgrounds
}
\usepackage[most]{tcolorbox}
\usepackage{fontawesome5}
\usepackage{url}
\usepackage{longtable}
\usepackage{tabularx}
\usepackage{xltabular}
\usepackage{caption}
\usepackage{etoc}
\usepackage{listings}

\hypersetup{colorlinks=true}
\usepackage{titlesec}
\titleformat*{\section}{\large\bfseries}
\renewcommand{\citet}{\citep}

\definecolor{selfevolagent_dark}{HTML}{1B42E0}
\definecolor{selfevolagent_light}{HTML}{5276F6}
\definecolor{selfevolagent_lighter}{HTML}{EDF1FA}
\definecolor{metabg}{HTML}{EDF1FA}
\definecolor{metablue}{HTML}{5276F6}
\definecolor{metafg}{HTML}{1C2B33}

\definecolor{rowlight}{RGB}{238, 240, 252}
\definecolor{rowdeep}{RGB}{216, 220, 248}

\newtcolorbox{takeawaybox}{
  colback=rowlight,
  colframe=blue!45!black,
  boxrule=0.5pt,
  arc=2pt,
  left=5pt,
  right=5pt,
  top=4pt,
  bottom=4pt,
  boxsep=1pt,
  before skip=6pt,
  after skip=6pt
}

\definecolor{codebg}{RGB}{245,245,245}
\definecolor{codecomment}{RGB}{0,128,0}
\definecolor{codekeyword}{RGB}{220,20,60}

\lstdefinestyle{pytorchstyle}{
    backgroundcolor=\color{codebg},
    commentstyle=\color{codecomment},
    keywordstyle=\color{codekeyword},
    numberstyle=\tiny\color{gray},
    basicstyle=\ttfamily\footnotesize,
    breaklines=true,
    keepspaces=true,
    numbers=left,
    numbersep=5pt,
    showspaces=false,
    showstringspaces=false,
    tabsize=4,
    language=Python
}

\newcommand{\cmark}{\textcolor{ForestGreen}{\ding{52}}}
\newcommand{\xmark}{\textcolor{BrickRed}{\ding{56}}}
\newcommand{\pmark}{\textcolor{Orange}{\textbf{$\triangle$}}}

\newcommand{\rev}[1]{#1}
\newcommand{\revcolor}{}
\newenvironment{revblock}{}{}

\definecolor{rootcolor}{RGB}{27, 66, 224}
\definecolor{catcolor}{RGB}{82, 118, 246}
\definecolor{subcatcolor}{RGB}{145, 172, 250}
\definecolor{papercolor}{RGB}{237, 241, 250}

\title{MiniSkydive: Exploring Open-Source Full-Duplex Agents \\ for Real-Time Computer Use and Interaction}

\author{
MiG Team\thanks{Full authors are listed in the Contributors section.}
\\
Nanjing University
\\
\footnotesize{
\url{https://github.com/MiG-NJU/MiniSkydive}
}
}

\begin{document}

\maketitle

\input{1_abstract}

\input{body}

\section*{Contributors}

Chang Nie, Xiaoyu Liu, Yuhao Ji, Shaoqi Dong, Yuxuan Du, Chaoyou Fu.

\bibliographystyle{plainnat}
\bibliography{citation}

\newpage
\appendix
\input{7_appendix}
\end{document}

%% file: 1_abstract.tex
\begin{abstract}

Computer-use agents (CUAs) are moving toward real-time human--AI desktop collaboration.
However, existing open-source CUAs remain turn-based and rely on heavyweight reasoning, failing to meet real-time requirements, whereas emerging full-duplex multimodal models (e.g., MiniCPM-o~4.5) are designed primarily for spoken dialogue and fall short on desktop tasks.
This paper presents \textbf{MiniSkydive}, a training-free full-duplex agent for real-time computer use and interaction. MiniSkydive is based on three core designs.
First, we decouple continuous audio-visual perception from action execution, allowing the agent to act proactively as the user speaks and respond immediately to interruptions.
Second, we unify fast execution (System~1) and slow reasoning (System~2) over a shared context, combining low-latency GUI control with on-demand deliberate planning.
Third, we pair a compact rolling context with on-demand recall of raw interaction history, bounding context length without losing memory details.
Coupling these designs enables responsive desktop collaboration and reliable long-horizon computer use.
We conduct experiments to validate the effectiveness of MiniSkydive.
On desktop tasks, MiniSkydive matches deliberative CUAs on OSWorld-Verified with \textbf{18.4\%} fewer steps while surpassing the real-time CUA Freefall by \textbf{28.1\%}.
On \rev{our controlled real-time benchmark} Skydive-Arena, we reveal a clear gap between current open-source agents and closed-source Skydive, yet MiniSkydive still surpasses the real-time CUA Open-Skydive by \textbf{22.6\%} in normalized score.
For streaming interaction on OmniInteract, it outperforms all full-duplex and omni-modal baselines (e.g., Gemini~2.5 Flash Live and MiniCPM-o~4.5) by at least \textbf{12.9\%} in Global IA-QTF1, delivering a more responsive and reliable \rev{user experience}.

\end{abstract}

%% file: body.tex
\input{2_introduction}
\input{3_related_work}
\input{4_method}
\input{4b_skydive_arena}
\input{5_experiments}
\input{6_conclusion}

%% file: 2_introduction.tex
\begin{figure}[t]
\centering
\includegraphics[width=\textwidth]{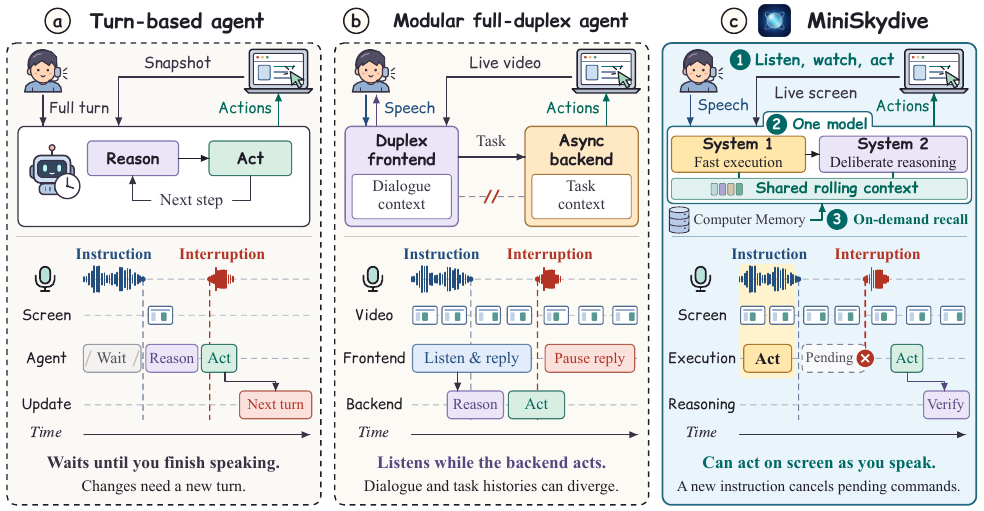}
\caption{Real-time interaction in three computer-use architectures.
(a)~A turn-based computer-use agent waits for a complete instruction, captures a static screenshot, and reasons before each action.
(b)~A modular full-duplex agent handles continuous audio and video but delegates complex tasks to an asynchronous backend, which can fragment context and memory.
(c)~MiniSkydive (1)~can act while the user speaks and cancel pending commands on interruption, (2)~unifies fast execution (System~1) and deliberate reasoning (System~2) in one model over a shared context, and (3)~pairs a compact rolling context with on-demand recall of raw interaction history.
The gold band shows concurrent speech, screen updates, and action. Timing and frame counts are schematic.}
\label{fig:paradigm}
\end{figure}

\section{Introduction}
\label{sec:intro}

The goal of a computer-use agent (CUA) is to operate digital environments on behalf of, and together with, human users~\citep{xie2024osworld,qin2025uitars,wang2025opencua}.
Recent advances in GUI foundation models, synthetic environments, and online reinforcement learning~\citep{xu2026guiowl15,huang2026evocua15,lv2026scalecua,jin2026softwaregym,ma2026adm} have substantially improved performance on offline desktop benchmarks~\citep{xie2024osworld,xie2025osworldverified}.
Despite this progress, existing CUAs remain bound to a half-duplex, turn-based loop that waits for a complete instruction, captures a static screenshot, and spends seconds on chain-of-thought reasoning before each action~\citep{dong2026aapt,bai2026efficientgui}.
Even recent latency-oriented methods, such as pre-compiled policy trees~\citep{dong2026aapt}, experience reuse~\citep{park2026pastforward}, and speculative execution~\citep{zhou2026hybridspec,wang2026eidolon}, still assume static upfront instructions rather than continuous user interaction.
As a result, current CUAs fall short in live human--AI desktop collaboration, where the screen changes continuously and users speak incrementally or interrupt while the agent acts.

Conversely, full-duplex multimodal models~\citep{defossez2024moshi,cui2026minicpmo45,zhang2026aerorealtime} support continuous audio-video streams and spoken interruptions~\citep{omniinteract2026,chen2026dive,chen2026avduplexbench}, enabling fluid real-time interaction.
However, these models primarily focus on spoken dialogue and offer limited support for complex desktop tasks.
To extend their capabilities, recent duplex systems delegate heavy reasoning and tool execution to asynchronous backends~\citep{huang2026duplexomni,gander2026omni,antgroup2026venus,chen2026duopra}.
Yet keeping interaction and execution in separate contexts fragments interaction history and hinders coordination on long-horizon tasks.

Recently, OpenAI pioneered Skydive~\citep{openai2026skydive}, a full-duplex desktop agent demonstrating real-time collaboration over live voice and screen streams, yet its model and system architecture remain closed-source.
Subsequent open-source efforts, such as Freefall~\citep{boulanouar2026freefall} and Open-Skydive~\citep{valenteam2026openskydive}, build real-time desktop control around off-the-shelf models, but remain largely turn-based and lack basic memory and planning capabilities.
This paper presents \textbf{MiniSkydive}, a training-free full-duplex agent for real-time computer use and interaction.
Our key insight is that, even without specialized duplex post-training, full-duplex desktop collaboration can be unlocked in an off-the-shelf multimodal model (e.g., DeepSeek-V4.1-Flash~\citep{xu2026deepseek}) by decoupling when it perceives, acts, and reasons while keeping its context unified~\citep{yakushev2026async}.
Concretely, as illustrated in Figure~\ref{fig:paradigm}, MiniSkydive is built on three core designs.
(1)~It processes streaming speech and live screen updates asynchronously from action execution, breaking turn-based blocking so the agent acts as the user speaks and responds immediately to interruptions.
(2)~It unifies fast execution (System~1) and deliberate reasoning (System~2) within a single model over a shared context, moving verification and planning off the critical path without fragmenting context across separate modules.
(3)~It pairs a compact rolling context with on-demand recall of raw interaction history~\citep{nie2026personavlm,nie2026lightomni,shao2026clm}, bounding active prompt length for low-latency serving while retaining exact long-horizon memory.
Coupling these three designs equips an off-the-shelf multimodal model with both sub-second full-duplex responsiveness and reliable long-horizon desktop execution.

We evaluate MiniSkydive across three core capabilities required for live desktop collaboration and interaction.
(1)~\textbf{Complex task execution:} on OSWorld-Verified~\citep{xie2025osworldverified}, MiniSkydive reaches a 47.5\% score, matching deliberative turn-based CUAs with 18.4\% fewer steps while surpassing the real-time CUA Freefall~\citep{boulanouar2026freefall} by 28.1\%.
(2)~\textbf{Real-time control:} on Skydive-Arena\rev{, a controlled benchmark of 13 interactive tasks we introduce to bridge static desktop and dialogue-only evaluations (\S\ref{sec:arena})}, evaluation reveals a clear gap between current open-source agents and closed-source Skydive, yet MiniSkydive ranks first among open-source methods across all five categories with an average score of 453.0, surpassing Open-Skydive~\citep{valenteam2026openskydive} by 226.2 points and turn-based Baseline CUA by 110.2 points.
(3)~\textbf{Proactive interaction:} on OmniInteract~\citep{omniinteract2026}, MiniSkydive achieves 0.494 Global IA-QTF1 at 865\,ms latency, ranking first among all compared methods and outperforming full-duplex and omni-modal baselines (e.g., Gemini~2.5 Flash Live and MiniCPM-o~4.5~\citep{cui2026minicpmo45}) by at least 12.9\%, with pronounced gains on proactive alerts and nested interruptions.
Across all three benchmarks, MiniSkydive bridges desktop-centric CUAs and dialogue-centric full-duplex models within one unified system.

In summary, our contributions are \rev{fourfold}:
\begin{itemize}
    \item We introduce MiniSkydive, an open-source, training-free full-duplex desktop agent that supports continuous audio-visual perception, proactive execution during user speech, and immediate interruption handling.
    \item We design a single-model System~1 and System~2 coordination mechanism over a shared context, paired with a compact rolling context and on-demand raw history recall to preserve long-horizon memory at low inference latency.
    \item \rev{We introduce Skydive-Arena, a calibrated, controlled real-time desktop benchmark of 13 interactive tasks that bridges static offline CUA suites and dialogue-only streaming evaluations.}
    \item We conduct comprehensive evaluations across real-time control, streaming proactive interaction, and long-horizon desktop execution, demonstrating consistent gains over open-source turn-based CUAs, real-time CUA prototypes, and full-duplex multimodal models while diagnosing the remaining gap to closed-source Skydive.
\end{itemize}

%% file: 3_related_work.tex
\section{Related Work}
\label{sec:related}

\paragraph{Computer-Use Agents.}
Execution-verified benchmarks such as OSWorld~\citep{xie2024osworld,xie2025osworldverified}, WindowsAgentArena~\citep{bonatti2024windowsagentarena}, ScreenSpot-Pro~\citep{li2025screenspotpro}, and Online-Mind2Web~\citep{xue2025onlinemind2web} have driven rapid progress in autonomous GUI control.
Recent open-source systems improve offline task completion either by training native GUI foundation models with synthetic environments and online reinforcement learning~\citep{qin2025uitars,wang2025uitars2,wang2025opencua,xie2025jedi,lin2025showui,xu2026guiowl15,huang2026evocua15,lv2026scalecua,jin2026softwaregym,ma2026adm} or by orchestrating multi-turn and human-collaborative agent workflows~\citep{wu2024oscopilot,agashe2025agents2,zhang2026ufo2,song2025coact1,yang2025gta1,huq2025cowpilot,chiba2026talk2agent}.
To reduce the multi-second delay of pre-action reasoning, recent studies explore pre-compiled policy trees~\citep{dong2026aapt}, experience reuse~\citep{li2026guiflow,park2026pastforward}, and speculative execution~\citep{zhou2026hybridspec,wang2026eidolon}, yet these methods remain half-duplex executors bound to static upfront instructions.
Following OpenAI's closed-source Skydive~\citep{openai2026skydive}, open-source real-time desktop prototypes such as Freefall~\citep{boulanouar2026freefall} and Open-Skydive~\citep{valenteam2026openskydive} build low-latency voice-and-screen control around off-the-shelf models, but rely on stateless single-step decoding without unified post-action deliberation and lossless visual recall.
In contrast, MiniSkydive achieves both sub-second full-duplex responsiveness and deliberate multi-step desktop control within a single off-the-shelf model.

\paragraph{Full-Duplex Multimodal Models.}
Real-time speech and audio-visual interaction has evolved from early full-duplex voice models~\citep{defossez2024moshi,wang2024freezeomni}, streaming omni-modal models~\citep{fu2025vita15,xu2025qwen25omni,xu2025qwen3omni}, and reflexive streaming video agents such as Light-Omni~\citep{nie2026lightomni} to native audio-visual duplex architectures including MiniCPM-o~4.5~\citep{cui2026minicpmo45} and Aero~Realtime~\citep{zhang2026aerorealtime}, evaluated on continuous interaction benchmarks~\citep{lin2025fullduplexbench,omniinteract2026,chen2026dive,chen2026avduplexbench}.
While effective for spoken turn-taking and barge-in, native full-duplex models are tailored for dialogue and rely on relatively small backbones with specialized duplex post-training, resulting in weak desktop GUI grounding.
To handle tool use and complex tasks, recent duplex frameworks delegate heavy reasoning to asynchronous backend modules~\citep{huang2026duplexomni,gander2026omni,antgroup2026venus,chen2026duopra}.
However, communicating across separate frontend and backend models disconnects live visual perception from execution memory.
MiniSkydive instead unifies fast execution (System~1) and deliberate verification and planning (System~2) in one multimodal model over a shared context, avoiding both duplex post-training and cross-model fragmentation.

\paragraph{Long-Horizon Agent Memory.}
Constrained by finite context windows, converting long interaction histories into maintainable, manageable, and reusable memory has attracted growing attention~\citep{hu2025memory,bai2026efficientgui}.
In text-based agents, recent memory systems extract, organize, or actively edit historical interactions into structured external stores and compact working contexts~\citep{chhikara2025mem0,xu2026mem,shao2026clm}.
Extending beyond text, multimodal memory systems such as M3-Agent~\citep{long2025m3agent} and PersonaVLM~\citep{nie2026personavlm} consolidate long-horizon audio-visual and visual-linguistic streams into episodic and semantic memories for multi-turn retrieval.
However, multi-stage memory consolidation and retrieval add overhead to real-time control loops~\citep{bai2026efficientgui,yakushev2026async}, whereas real-time desktop systems that discard visual history across turns~\citep{boulanouar2026freefall,valenteam2026openskydive} lose fine-grained screen and speech details.
MiniSkydive bridges this gap by pairing a compact rolling context with an external raw interaction store recalled on demand by System~2, sustaining fast active inference without losing exact historical evidence, as summarized in Table~\ref{tab:related_comparison}.

\begin{revblock}
\paragraph{Real-Time and Interactive Agent Benchmarks.}
Evaluating full-duplex desktop agents exposes a structural gap across existing benchmarks.
Offline desktop suites such as OSWorld-Verified~\citep{xie2025osworldverified} faithfully capture complex multi-application workflows, yet implicitly assume a static goal and a frozen environment while the agent thinks, hiding how deliberation latency degrades live control.
Conversely, streaming multimodal benchmarks such as OmniInteract~\citep{omniinteract2026} evaluate continuous audio-visual perception and spoken interruptions, but restrict output to dialogue without GUI operation or environment state changes.
Recent efforts narrow parts of this gap: Gym-Anything-RT~\citep{aggarwal2026gymanythingrt} and Realtime-Bench~\citep{tang2026realtimebench} introduce non-blocking clocks where environments evolve during inference, while InterruptBench~\citep{zou2026interruptbench} and DuplexGUI~\citep{hu2026duplexgui} evaluate mid-task instruction revisions and interruptions.
However, none jointly test continuous visual and physical dynamics, live audio-visual temporal grounding, selective spoken action inhibition, and long-horizon memory overwriting within a single closed-loop desktop interface.
To complement OSWorld-Verified and OmniInteract, we introduce \textbf{Skydive-Arena} (\S\ref{sec:arena}), positioned against prior benchmarks in Table~\ref{tab:benchmark_comparison}.
\end{revblock}

\begin{table}[!t]
\centering
\caption{Comparison of MiniSkydive with representative CUAs and multimodal models across capabilities for real-time full-duplex desktop collaboration. \cmark: supported, \pmark: partial, \xmark: unsupported.}
\label{tab:related_comparison}
\resizebox{\textwidth}{!}{%
\begin{tabular}{lcccccc}
\toprule
\textbf{Methods} & \textbf{Full-Duplex} & \textbf{Low-Latency} & \textbf{Planning} & \textbf{Memory} & \textbf{Computer-Use} & \textbf{Training-Free} \\
\midrule
System-2-Based CUAs (GUI-Owl-1.5, OpenCUA) & \xmark & \xmark & \cmark & \pmark & \cmark & \xmark \\
Speculative CUAs (AAPT, Eidolon) & \xmark & \cmark & \cmark & \pmark & \cmark & \pmark \\
Real-Time CUAs (Freefall, Open-Skydive) & \pmark & \cmark & \xmark & \xmark & \pmark & \cmark \\
Full-Duplex Models (MiniCPM-o, DuplexOmni) & \cmark & \cmark & \pmark & \pmark & \xmark & \xmark \\
\rowcolor{rowlight}
\textbf{MiniSkydive (Ours)} & \cmark & \cmark & \cmark & \cmark & \cmark & \cmark \\
\bottomrule
\end{tabular}%
}
\end{table}

\begin{table}[!t]
\centering
\revcolor
\caption{\rev{Comparison of Skydive-Arena with representative desktop, streaming, and real-time agent benchmarks. \cmark: directly evaluated, \pmark: partially covered or event-checkpointed, \xmark: unsupported.}}
\label{tab:benchmark_comparison}
\resizebox{\textwidth}{!}{%
\revcolor
\begin{tabular}{lccccc}
\toprule
\textbf{Benchmark} & \textbf{Non-Blocking Clock} & \textbf{Live Audio Grounding} & \textbf{GUI Operation} & \textbf{Interruption \& Revision} & \textbf{State Memory} \\
\midrule
OSWorld-Verified~\citep{xie2025osworldverified} & \xmark & \xmark & \cmark & \xmark & \pmark \\
OmniInteract~\citep{omniinteract2026} & \cmark & \cmark & \xmark & \cmark & \cmark \\
InterruptBench~\citep{zou2026interruptbench} & \xmark & \xmark & \cmark & \cmark & \pmark \\
Gym-Anything-RT~\citep{aggarwal2026gymanythingrt} & \cmark & \xmark & \cmark & \xmark & \pmark \\
Realtime-Bench~\citep{tang2026realtimebench} & \cmark & \pmark & \cmark & \pmark & \pmark \\
DuplexGUI~\citep{hu2026duplexgui} & \pmark & \pmark & \cmark & \cmark & \cmark \\
\rowcolor{rowlight}
\textbf{Skydive-Arena (Ours)} & \cmark & \cmark & \cmark & \cmark & \cmark \\
\bottomrule
\end{tabular}%
}
\end{table}

%% file: 4_method.tex
\begin{figure}[t]
\centering
\includegraphics[width=\textwidth]{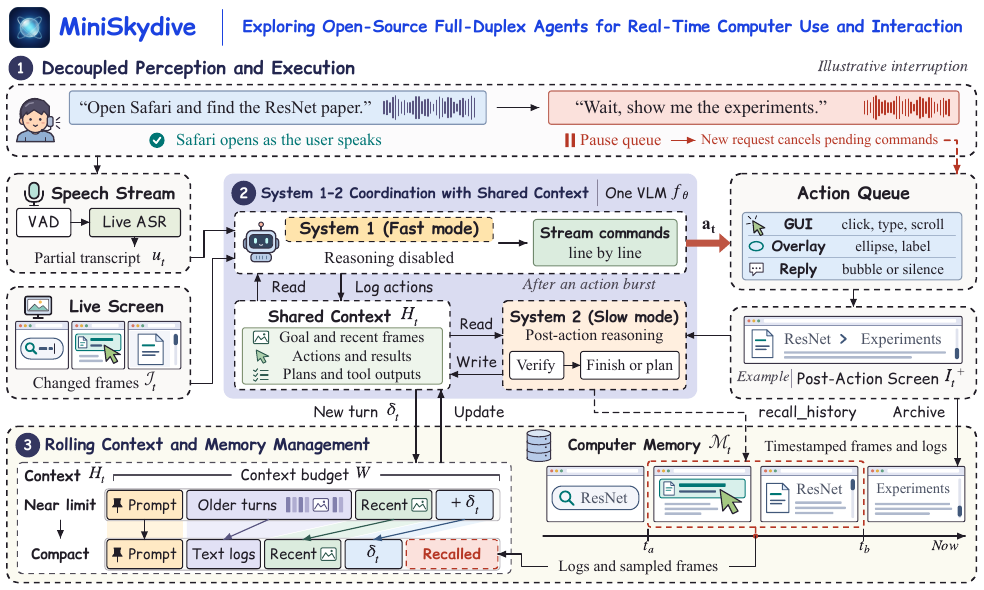}
\caption{Architecture of MiniSkydive.
Design~1 (\S\ref{sec:perception}) decouples streaming voice and live screen perception from desktop action execution, enabling proactive acting and immediate speech barge-in.
Design~2 (\S\ref{sec:coordination}) unifies fast System~1 execution and post-action System~2 verification or planning within one vision-language model over a shared context $H_t$.
Design~3 (\S\ref{sec:memory}) keeps $H_t$ compact via rolling compaction while archiving raw session history for on-demand recall.
The interruption and screen sequence are illustrative.}
\label{fig:architecture}
\end{figure}

\section{Method}
\label{sec:method}

We consider real-time human--AI desktop collaboration over a continuous audio stream $A_{\le t}$ and a live screen stream $V_{\le t}$ at wall-clock time $t \ge 0$.
Conventional turn-based CUAs serialize perception, reasoning, and execution into a blocking loop, stalling live interaction while waiting for utterance completion and generating long reasoning traces.
Conversely, splitting live dialogue and task execution across separate frontend and backend models causes visual grounding drift and fragments interaction history.
As shown in Figure~\ref{fig:architecture}, MiniSkydive addresses both bottlenecks within a single off-the-shelf vision-language model $f_\theta$ through three coordinated designs:
(1)~decoupled perception and execution (\S\ref{sec:perception}),
(2)~System~1--2 coordination over a shared context $H_t$ (\S\ref{sec:coordination}), and
(3)~rolling context compaction paired with on-demand session memory recall (\S\ref{sec:memory}).

\subsection{Decoupled Perception and Execution}
\label{sec:perception}

To eliminate turn-based blocking, MiniSkydive decouples continuous audio-visual perception from action execution, allowing listening, watching, and acting to run concurrently.

\paragraph{Continuous Audio-Visual Perception.}
In the background, MiniSkydive continuously processes the incoming audio stream $A_{\le t}$ and live screen stream $V_{\le t}$ up to time $t$:
\begin{equation}
    u_t = \Phi_{\mathrm{aud}}(A_{\le t}), \qquad
    \mathcal{I}_t = \Phi_{\mathrm{vis}}(V_{\le t}), \qquad
    \mathrm{wake}(t) = \mathbb{I}[u_t \neq \varnothing] \lor \mathbb{I}[\mathcal{I}_t \neq \varnothing].
    \label{eq:perception}
\end{equation}
Here $\Phi_{\mathrm{aud}}$ pairs voice activity detection~\citep{silero2026vad} with streaming speech recognition~\citep{shi2026qwen3asr} to emit live transcripts $u_t$, including partial utterances while the user is still speaking.
In parallel, $\Phi_{\mathrm{vis}}$ monitors frame-level screen changes and collects a compact burst of recent changed frames $\mathcal{I}_t$ whenever the visual state updates.
Rather than waiting for the user to finish speaking, $\mathrm{wake}(t)$ triggers execution immediately upon incoming speech via \emph{speech barge-in} ($u_t \neq \varnothing$) or visual updates via \emph{frames wake-up} ($\mathcal{I}_t \neq \varnothing$).

\paragraph{Streaming Execution and Interruption.}
Execution is likewise streamed rather than buffered.
Instead of waiting for a full multi-step response to finish decoding, the live desktop runtime streams plain-text command lines and executes each primitive as soon as its line is decoded.
The unified action space spans desktop GUI primitives (\texttt{open\_app}, \texttt{click}, \texttt{type}, \texttt{scroll}), transparent screen overlays (\texttt{ellipse}, \texttt{ink}, \texttt{labels}, \texttt{captions}) for non-intrusive visual guidance without moving the user's cursor, and interactive \texttt{reply} commands or silence when no response is needed.
In live desktop deployment, \texttt{reply} renders immediately as a floating HUD bubble or live caption to avoid speaker-to-microphone echo, with optional streaming TTS synthesis for spoken output, while standardized benchmarks instantiate the corresponding GUI or dialogue subset under each benchmark's evaluation schema (\S\ref{sec:setup} and Appendix~\ref{app:prompts}).
Whenever new user speech arrives during an ongoing action burst, pending commands are canceled at once so the agent re-grounds on the updated instruction and screen.

\subsection{System 1--2 Coordination with Shared Context}
\label{sec:coordination}

Standard CUAs generate a long chain-of-thought (CoT) trace before every GUI action, delaying first-action response by seconds, whereas removing CoT altogether leads to unverified clicks and compounding errors on multi-step tasks.
Rather than delegating across separate frontend and backend models, MiniSkydive adopts an act-first, post-action CoT schedule that unifies fast execution (System~1) and deliberate reasoning (System~2) within the same vision-language model $f_\theta$ over a shared context $H_t$:
\begin{equation}
\begin{aligned}
    \text{System~1 (Fast mode):} \quad & \mathbf{a}_t \sim f_\theta(\,\cdot \mid H_t, \mathcal{I}_t, u_t,\, z = \varnothing), \\
    \text{System~2 (Slow mode):} \quad & (z_t, v_t) \sim f_\theta(\,\cdot \mid H_t \oplus \mathbf{a}_t, I_t^+),
\end{aligned}
\label{eq:coordination}
\end{equation}
where $\oplus$ denotes appending to the shared context, and reasoning intensity is toggled on the same model weights via native inference parameters, with \texttt{thinking="disabled"} for $z = \varnothing$ in System~1 and low-effort deliberation via \texttt{effort="low"} in System~2.

\paragraph{Fast Execution (System~1).}
Triggered by incoming speech or screen updates, System~1 disables CoT ($z = \varnothing$) and directly streams a short action burst $\mathbf{a}_t = (a_{t,1}, \dots, a_{t,K})$ conditioned on $(H_t, \mathcal{I}_t, u_t)$.
Because $\mathbf{a}_t$ consists only of compact action directives over the shared context $H_t$, emitting actions upfront adds negligible overhead relative to CoT generation, achieving sub-second response latency while grounding coordinates in the native visual space of $f_\theta$.

\paragraph{Post-Action Verification and Planning (System~2).}
When an action burst ends, screen progress stalls, or a multi-step goal requires checking, System~2 performs CoT reasoning over the updated context $H_t \oplus \mathbf{a}_t$ and post-action screen $I_t^+$.
Reasoning after execution not only removes CoT latency from first-action response, but also grounds deliberation in real visual feedback rather than pre-action speculation.
System~2 produces a concise reasoning trace $z_t$ and a structured JSON decision $v_t$ that either verifies task progress with a concrete next-step plan or issues a live desktop tool directive: \texttt{run\_bash} for local shell inspection or \texttt{recall\_history} to retrieve archived history over an interval $\psi_t = [t_a, t_b]$.
Executed System~1 actions and verified System~2 plans or tool outputs append directly to $H_t$, while transient thinking tokens $z_t$ are discarded.
In continuously changing scenes, System~2 runs asynchronously in the background, updating $H_t$ to steer subsequent System~1 actions without blocking real-time interaction.

\subsection{Rolling Context and Memory Management}
\label{sec:memory}

Long-horizon desktop tasks and multi-minute audio-visual sessions accumulate hundreds of screenshots, utterances, and action logs.
Keeping the entire raw trajectory inside $H_t$ causes prompt length and inference latency to grow continuously, whereas naive window truncation permanently discards earlier user instructions and visual cues.
MiniSkydive decouples active inference context from full session storage by pairing the bounded rolling context $H_t$ with an external computer memory $\mathcal{M}_t$:
\begin{equation}
    H_{t+1} = \mathcal{C}_W\!\Big(H_t \oplus \delta_t \oplus \mathcal{R}(\mathcal{M}_t, \psi_t)\Big), \qquad
    \mathcal{R}\big(\mathcal{M}_t, [t_a, t_b]\big) = \big\{(\tau, x) \in \mathcal{M}_t \mid \tau \in [t_a, t_b]\big\},
    \label{eq:rolling_memory}
\end{equation}
where $\delta_t$ is the newly appended turn, $\mathcal{C}_W$ bounds active context under budget $W$, and $\mathcal{R}$ recalls raw history from $\mathcal{M}_t$ over a queried range $\psi_t = [t_a, t_b]$ on demand, defaulting to $\mathcal{R} = \varnothing$ otherwise.

\paragraph{Compact Rolling Context.}
To keep active inference fast over long sessions, $\mathcal{C}_W$ maintains $|H_{t+1}| \le W$ through three deterministic rules.
First, it pins the system prompt and active task goal so global intent is never evicted.
Second, it filters out passive silent monitoring ticks so idle observation does not displace meaningful interaction history.
Third, when active context exceeds budget $W$, a rule-based compactor strips raw image payloads from older unpinned turns in contiguous blocks while preserving their timestamped speech, action, and state text logs.
Because compaction performs no extra LLM summarization call, it adds zero inference latency while keeping recent screen frames in full visual detail.

\paragraph{Computer Memory and On-Demand Recall.}
Outside the active window, MiniSkydive continuously persists all raw session events across applications into $\mathcal{M}_t = \{(\tau_i, x_i)\}_{i=1}^{N_t}$, archiving utterances, executed commands, verification and shell outputs, and timestamped screenshots on disk.
Storing $\mathcal{M}_t$ externally preserves complete session fidelity at zero active token cost.
Whenever System~2 needs fine-grained details that have rolled out of $H_t$---either by issuing an explicit \texttt{recall\_history} query $\psi_t = [t_a, t_b]$ for earlier spoken constraints and command outputs, or automatically when a rapid screen-motion burst settles---it retrieves archived events and evenly sampled keyframes from $\mathcal{M}_t$ into $H_{t+1}$.

%% file: 4b_skydive_arena.tex
\begin{figure}[!t]
\centering
\includegraphics[width=\textwidth]{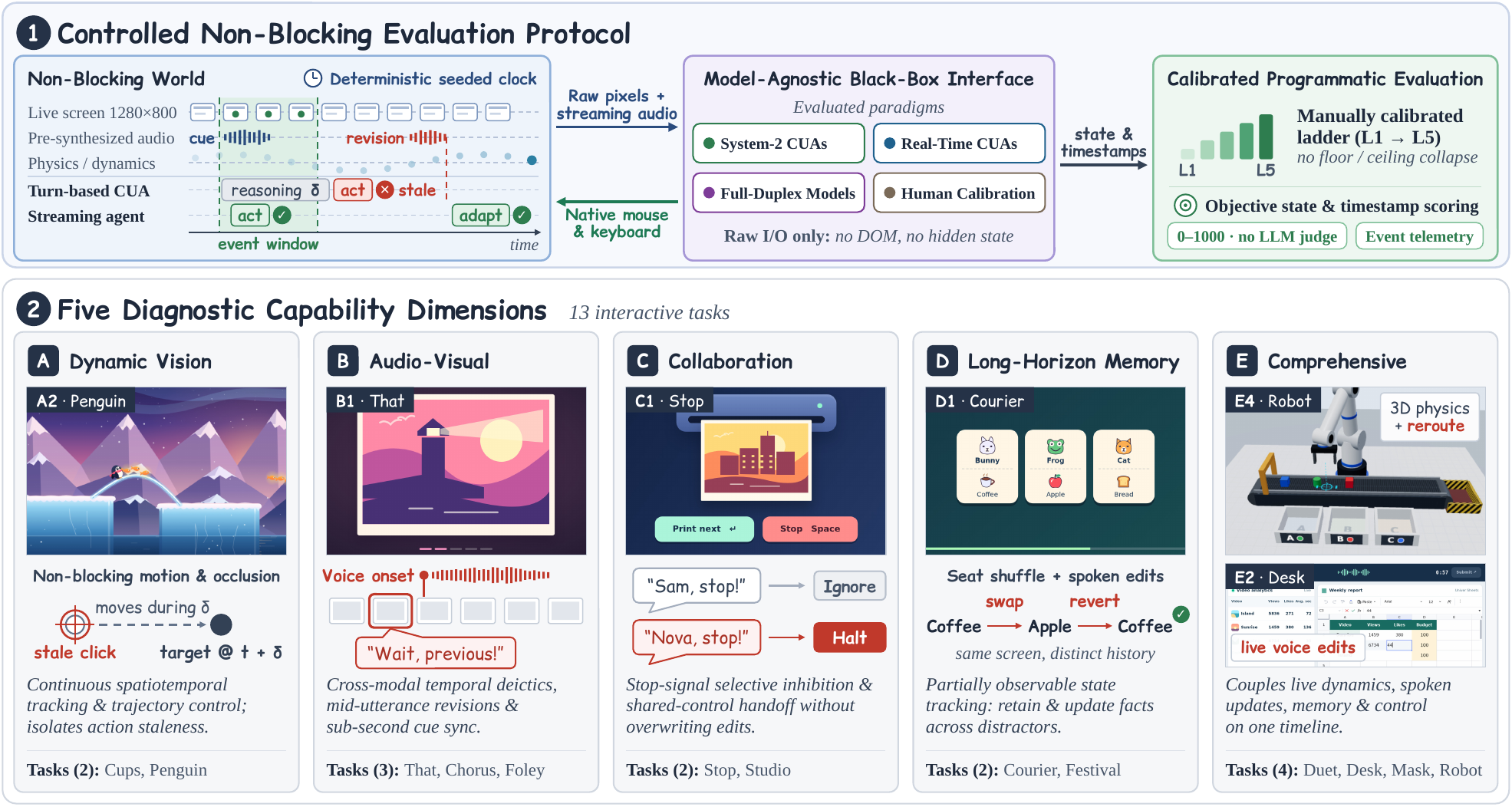}
\caption{\rev{Overview of Skydive-Arena.
Top: controlled non-blocking evaluation protocol pairing a deterministic world clock and pre-synthesized audio stream with a unified screen/audio and mouse/keyboard interface, manually calibrated difficulty ladders, and objective programmatic scoring.
Bottom: the five capability categories (Categories~A--E) across 13 interactive tasks, illustrated with representative English gameplay frames spanning dynamic vision, audio-visual coordination, real-time collaboration, long-horizon memory, and comprehensive interactive scenarios.}}
\label{fig:arena_overview}
\end{figure}

\begin{revblock}
\section{Skydive-Arena}
\label{sec:arena}

To bridge the evaluation gap between offline desktop execution and dialogue-only streaming benchmarks identified in \S\ref{sec:related} (Table~\ref{tab:benchmark_comparison}), we introduce \textbf{Skydive-Arena}, a controlled benchmark of 13 interactive tasks for real-time human--AI desktop collaboration (Figure~\ref{fig:arena_overview}).
Below, we describe the evaluated task categories and capabilities (\S\ref{sec:arena_tasks}) and the evaluation setup (\S\ref{sec:arena_setup}).

\subsection{Evaluation Tasks and Capabilities}
\label{sec:arena_tasks}

Skydive-Arena organizes its 13 interactive tasks into five capability categories covering the core demands of live desktop collaboration, with complete task specifications and level progressions provided in Appendix~\ref{app:skydive_arena}.

\begin{itemize}[leftmargin=1.5em, itemsep=2.5pt, topsep=3pt]
    \item \textbf{Category A: Dynamic Vision.}
    Tests continuous visual tracking and precise control as objects move, cross paths, or become occluded, measuring whether slow responses cause actions to miss targets.
    \item \textbf{Category B: Audio-Visual Coordination.}
    Tests temporal alignment across speech, sound, and vision.
    Correct actions require linking spoken references to the exact moment an image appears, tracking target musical patterns across rule switches, and matching sound cues to live visual events.
    \item \textbf{Category C: Real-Time Collaboration.}
    Tests how well an agent cooperates with a human partner during ongoing work.
    The agent must stop only when directly addressed rather than reacting to unrelated remarks, follow mid-task revisions as they arrive, and yield control cleanly without undoing a partner's edits.
    \item \textbf{Category D: Long-Horizon Memory.}
    Tests working memory in settings where the current screen alone is not enough to decide the next action.
    Across intervening tasks, the agent must retain earlier visual and spoken facts and update them accurately as rules or assignments change.
    \item \textbf{Category E: Comprehensive Challenges.}
    Brings real-time perception, spoken updates, memory, and control together in richer interactive scenarios.
    These tasks range from rhythmic accompaniment and live spreadsheet editing to continuous privacy masking and conveyor-belt sorting, testing whether an agent can act promptly while staying accurate under evolving instructions.
\end{itemize}

\subsection{Evaluation Setup}
\label{sec:arena_setup}

\paragraph{Environment and Interaction Interface.}
Each task runs as a self-contained deterministic interactive environment driven by a non-blocking world clock, so visual motion, physics, and pre-synthesized audio continue advancing while the agent thinks.
Because trajectories and spoken cues are scheduled from fixed seeds, every evaluated method faces identical timing and content under reproducible conditions.
Across all tasks, agents operate through a unified black-box interface that provides raw screen frames and streaming audio as input and accepts only standard mouse and keyboard actions as output, without access to internal application state.

\paragraph{Manually Calibrated Difficulty Progression.}
Each task spans a progressive multi-level difficulty ladder whose motion speeds, response windows, cue density, and memory loads were manually calibrated through iterative human pilot testing.
Using human pilot sessions as calibration anchors keeps lower tiers within realistic human reaction budgets while scaling upper tiers to stress-test agent limits, yielding clear separation across deliberative CUAs, real-time CUAs, and full-duplex models without floor or ceiling collapse.

\paragraph{Programmatic Scoring and Metrics.}
Rather than relying on subjective LLM judges, every task computes objective programmatic scores directly from ground-truth environment state and action timestamps.
Scores are normalized to a unified 1,000-point scale per task alongside structured event logs recording action timing, revision latency, and errors, with full scoring rules detailed in Appendix~\ref{app:skydive_arena}.
\end{revblock}

%% file: 5_experiments.tex
\section{Experiments}
\label{sec:experiments}

We evaluate MiniSkydive across three core capabilities required for live desktop collaboration: complex desktop task execution on OSWorld-Verified~\citep{xie2025osworldverified}, real-time interactive control on Skydive-Arena \rev{(\S\ref{sec:arena})}, and proactive streaming interaction on OmniInteract~\citep{omniinteract2026}.

\begin{table}[!t]
\centering
\caption{Main results on OSWorld-Verified. Avg: mean task score. SR: strict binary success rate. Baseline CUA denotes a standard turn-based agent using multi-turn pre-action reasoning on the shared DeepSeek-V4.1-Flash backbone.}
\label{tab:osworld}
\small
\setlength{\tabcolsep}{24.8pt}
\begin{tabular}{lccc}
\toprule
\textbf{Method} & \textbf{Avg (\%)} $\uparrow$ & \textbf{SR (\%)} $\uparrow$ & \textbf{Avg Steps} $\downarrow$ \\
\midrule
\multicolumn{4}{l}{\textbf{System-2-Based CUAs}} \\
\hspace{1em}Baseline CUA & 47.2 & 46.7 & 20.6 \\
\hspace{1em}GUI-Owl-1.5-32B~\citep{xu2026guiowl15} & 39.2 & 38.6 & 28.2 \\
\hspace{1em}OpenCUA-72B~\citep{wang2025opencua} & 30.1 & 29.4 & \textbf{16.8} \\
\midrule
\multicolumn{4}{l}{\textbf{Real-Time CUAs}} \\
\hspace{1em}Freefall~\citep{boulanouar2026freefall} & 19.4 & 19.2 & 26.4 \\
\hspace{1em}Open-Skydive~\citep{valenteam2026openskydive} & 14.4 & 14.2 & 27.3 \\
\midrule
\multicolumn{4}{l}{\textbf{Full-Duplex and Omni-Modal Models}} \\
\hspace{1em}Qwen3-Omni-30B~\citep{xu2025qwen3omni} & 5.0 & 5.0 & 28.7 \\
\hspace{1em}MiniCPM-o~4.5~\citep{cui2026minicpmo45} & 0.3 & 0.3 & 29.8 \\
\midrule
\rowcolor{rowlight}
\textbf{MiniSkydive (Ours)} & \textbf{47.5} & \textbf{47.2} & \textbf{16.8} \\
\bottomrule
\end{tabular}
\end{table}

\begin{table}[!t]
\centering
\caption{Main results on Skydive-Arena. A: Dynamic Vision. B: Audio-Visual Coordination. C: Real-Time Collaboration. D: Long-Horizon Memory. E: Comprehensive Challenges. Bold: best open-source.}
\label{tab:skydive_arena}
\small
\setlength{\tabcolsep}{9.2pt}
\begin{tabular}{lcccccc}
\toprule
\textbf{Method} & \textbf{Avg} $\uparrow$ & \textbf{A: Vision} & \textbf{B: AV} & \textbf{C: Collab} & \textbf{D: Memory} & \textbf{E: Comp.} \\
\midrule
\multicolumn{7}{l}{\textbf{Closed-Source Proprietary Agent}} \\
\hspace{1em}\textcolor{black!65}{Skydive~\citep{openai2026skydive}} & \textcolor{black!65}{814.7} & \textcolor{black!65}{742.0} & \textcolor{black!65}{787.3} & \textcolor{black!65}{955.0} & \textcolor{black!65}{991.0} & \textcolor{black!65}{713.2} \\
\midrule
\multicolumn{7}{l}{\textbf{System-2-Based CUAs}} \\
\hspace{1em}Baseline CUA & 342.8 & 316.5 & 47.7 & 594.0 & 589.5 & 328.2 \\
\hspace{1em}GUI-Owl-1.5-32B~\citep{xu2026guiowl15} & 61.9 & 97.5 & 61.3 & 28.5 & 85.0 & 49.8 \\
\hspace{1em}OpenCUA-72B~\citep{wang2025opencua} & 33.2 & 65.5 & 42.3 & 34.0 & 16.0 & 18.2 \\
\midrule
\multicolumn{7}{l}{\textbf{Real-Time CUAs}} \\
\hspace{1em}Freefall~\citep{boulanouar2026freefall} & 200.4 & 202.0 & 3.3 & 538.5 & 208.5 & 174.2 \\
\hspace{1em}Open-Skydive~\citep{valenteam2026openskydive} & 226.8 & 214.0 & 95.3 & 524.0 & 173.5 & 209.8 \\
\midrule
\multicolumn{7}{l}{\textbf{Full-Duplex and Omni-Modal Models}} \\
\hspace{1em}Qwen3-Omni-30B~\citep{xu2025qwen3omni} & 45.8 & 57.5 & 43.3 & 111.0 & 29.5 & 17.5 \\
\hspace{1em}MiniCPM-o~4.5~\citep{cui2026minicpmo45} & 12.3 & 19.5 & 0.0 & 35.5 & 0.0 & 12.5 \\
\midrule
\rowcolor{rowlight}
\textbf{MiniSkydive (Ours)} & \textbf{453.0} & \textbf{335.5} & \textbf{158.3} & \textbf{784.5} & \textbf{740.0} & \textbf{423.5} \\
\bottomrule
\end{tabular}
\end{table}

\subsection{Experimental Setup}
\label{sec:setup}

\paragraph{Benchmarks and Metrics.}
On OSWorld-Verified~\citep{xie2025osworldverified}, we evaluate all 360 Ubuntu desktop tasks at $1920 \times 1080$ resolution within a 30-step budget, reporting mean task score (Avg), strict binary success rate (SR), and average steps.
\rev{On Skydive-Arena (\S\ref{sec:arena}), we evaluate all 13 manually calibrated interactive tasks on the English audio track at $1280 \times 800$ resolution, each programmatically scored out of 1,000 across the five diagnostic categories (Dynamic Vision, Audio-Visual Coordination, Real-Time Collaboration, Long-Horizon Memory, and Comprehensive Challenges), reporting overall and category average scores.}
On OmniInteract~\citep{omniinteract2026}, we evaluate 250 streaming audio-visual videos using the official evaluation pipeline across Global IA-QTF1, single-turn QA (1Q1A), proactive alerts, nested interruptions, multi-turn dialogue, real-time QA, nested chain completion score (NCCS), and response latency from frame intake to the first response token.

\paragraph{Baselines.}
We compare MiniSkydive against three baseline families:
(1)~\emph{System-2-based CUAs} that perform pre-action deliberation before each step, including Baseline CUA with multi-turn pre-action CoT, GUI-Owl-1.5-32B~\citep{xu2026guiowl15}, and OpenCUA-72B~\citep{wang2025opencua},
(2)~\emph{real-time CUAs}, including Freefall~\citep{boulanouar2026freefall} and Open-Skydive~\citep{valenteam2026openskydive},\footnote{Evaluated from the official repositories downloaded on December~18, 2026: \url{https://github.com/walidboulanouar/freefall} and \url{https://github.com/Valen-Team/open-skydive}.} and
(3)~\emph{full-duplex and omni-modal models}, including locally deployed Qwen3-Omni-30B-A3B~\citep{xu2025qwen3omni}, denoted Qwen3-Omni-30B, and MiniCPM-o~4.5~\citep{cui2026minicpmo45}, alongside published streaming results for Qwen3.5-Omni Flash Realtime, Gemini~2.5 Flash Live, and AURA on OmniInteract~\citep{omniinteract2026}.
On Skydive-Arena, we additionally evaluate OpenAI's closed-source Skydive~\citep{openai2026skydive} interactively under the same live browser protocol as a proprietary reference.

\paragraph{Implementation Details.}
To isolate system design from backbone capacity, MiniSkydive, its ablations, Baseline CUA, and the real-time CUA baselines all share DeepSeek-V4.1-Flash~\citep{xu2026deepseek} as the backbone, paired with local Silero-VAD~\citep{silero2026vad} and Qwen3-ASR-1.7B~\citep{shi2026qwen3asr} for causal streaming speech recognition, which takes roughly 45\,ms per speech segment on an NVIDIA H800 GPU.
In the streaming front-end, Silero-VAD uses a 0.5 speech threshold and emits incremental \texttt{partial\_speech} transcripts every 250\,ms after 300\,ms of voice activity, while $\Phi_{\mathrm{vis}}$ polls live screens every 85\,ms on Skydive-Arena, 120\,ms when active and 600\,ms when idle in live desktop sessions, and at 1\,fps on OmniInteract, waking on pixel changes above 0.35\%--2.0\% with up to 5 burst frames.
Reasoning intensity on the shared backbone is toggled via native API parameters: Baseline CUA uses high-effort pre-action reasoning (\texttt{effort="high"}), real-time CUA baselines disable reasoning (\texttt{thinking="disabled"}), and MiniSkydive disables reasoning in System~1 while using low-effort post-reasoning (\texttt{effort="low"}) in System~2.
All benchmark runs rely solely on model inference without lexical shortcut rules, and disable \texttt{run\_bash} shell execution and desktop overlays on GUI benchmarks for fair comparison, with full prompt templates given in Appendix~\ref{app:prompts}.
On OmniInteract, streamed text responses are aligned directly into the official \texttt{wav\_transcript.json} format without intermediate neural TTS re-synthesis to avoid cascaded TTS--ASR noise, while attaching an external streaming TTS engine in voice-only deployment adds roughly 100--150\,ms first-chunk synthesis delay.
Other open-weight models run locally on NVIDIA H800 GPUs using structured GUI action prompts on desktop tasks and native streaming inference on OmniInteract, where all locally run methods are scored by a unified DeepSeek-V4-Pro judge.

\begin{table}[!t]
\centering
\caption{Main results on OmniInteract. ``--'' denotes unreported metrics. $^\dagger$Published scores from~\citet{omniinteract2026}.}
\label{tab:omniinteract}
\resizebox{\textwidth}{!}{%
\begin{tabular}{lcccccccc}
\toprule
\textbf{Method} & \textbf{Global} $\uparrow$ & \textbf{1Q1A} & \textbf{Proactive} & \textbf{Nested} & \textbf{Multi-Turn} & \textbf{Realtime} & \textbf{NCCS} & \textbf{Latency (ms)} $\downarrow$ \\
\midrule
\multicolumn{9}{l}{\textbf{System-2-Based CUAs}} \\
\hspace{1em}Baseline CUA & 0.4158 & 0.5187 & 0.3450 & 0.5191 & 0.5186 & \textbf{0.5733} & 0.0790 & 1,786 \\
\midrule
\multicolumn{9}{l}{\textbf{Real-Time CUAs}} \\
\hspace{1em}Freefall~\citep{boulanouar2026freefall} & 0.4023 & 0.5025 & 0.3238 & 0.5254 & 0.4953 & 0.5450 & 0.0802 & 977 \\
\hspace{1em}Open-Skydive~\citep{valenteam2026openskydive} & 0.4911 & 0.6129 & 0.7894 & 0.5736 & 0.6252 & 0.5706 & 0.1107 & 1,001 \\
\midrule
\multicolumn{9}{l}{\textbf{Full-Duplex and Omni-Modal Models}} \\
\hspace{1em}Qwen3.5-Omni Flash Realtime$^\dagger$ & 0.3230 & 0.4010 & 0.1080 & 0.3790 & -- & 0.5240 & 0.0120 & -- \\
\hspace{1em}Gemini 2.5 Flash Live$^\dagger$ & 0.3440 & 0.4280 & 0.1210 & 0.3980 & -- & 0.5530 & 0.0010 & -- \\
\hspace{1em}AURA$^\dagger$ & 0.3630 & 0.4670 & 0.5490 & 0.5960 & -- & 0.3760 & 0.2700 & -- \\
\hspace{1em}Qwen3-Omni-30B~\citep{xu2025qwen3omni} & 0.3649 & 0.4845 & 0.6331 & 0.4678 & 0.4890 & 0.4397 & 0.0739 & 1,875 \\
\hspace{1em}MiniCPM-o~4.5~\citep{cui2026minicpmo45} & 0.3445 & 0.4209 & 0.6662 & 0.5753 & 0.3695 & 0.2700 & 0.2869 & 897 \\
\midrule
\rowcolor{rowlight}
\textbf{MiniSkydive (Ours)} & \textbf{0.4940} & \textbf{0.6755} & \textbf{0.8284} & \textbf{0.8072} & \textbf{0.6307} & 0.5620 & \textbf{0.5309} & \textbf{865} \\
\bottomrule
\end{tabular}%
}
\end{table}

\subsection{Main Results}
\label{sec:main_results}

\paragraph{Complex Desktop Task Execution.}
Table~\ref{tab:osworld} compares MiniSkydive with the three baseline families on OSWorld-Verified, with per-domain scores reported in Appendix~\ref{app:osworld}.
MiniSkydive achieves the highest overall score of 47.5\% and 47.2\% strict success rate in 16.8 steps, surpassing Freefall by 28.1\%, Open-Skydive by 33.1\%, and GUI-Owl-1.5-32B by 8.3\% while matching Baseline CUA in 3.8 fewer steps.
Examining the baselines reveals distinct failure modes across existing paradigms.
Real-time CUAs respond quickly, yet without post-action verification or persistent memory, a single missed click, unfocused input field, or unexpected dialog goes undetected and compounds across steps until the task fails.
Full-duplex and omni-modal models perform even worse because dialogue-centric backbones lack fine-grained spatial grounding on high-resolution $1080$p screens, repeatedly missing small toolbar icons and menu entries.
System-2-based CUAs remain reliable through step-by-step deliberation, but generating long reasoning traces before every routine click imposes multi-second pauses.
By acting immediately with System~1 and verifying actual screen transitions afterward with System~2 over a shared context, MiniSkydive eliminates pre-action delay while recovering promptly from UI errors.

\paragraph{Real-Time Interactive Control.}
Table~\ref{tab:skydive_arena} evaluates continuous real-time control on Skydive-Arena.
Among open-source methods, MiniSkydive ranks first overall with 453.0 out of 1,000 points, exceeding Baseline CUA by 110.2 points (11.0\% of full scale) and Open-Skydive by 226.2 points (22.6\% of full scale), leading all five diagnostic categories, and scoring non-zero on every game, as detailed in Appendix~\ref{app:skydive_arena}.
\rev{Moving from offline desktops to continuously evolving scenes exposes why offline accuracy and raw speed alone fail to transfer to live collaboration.
Although Baseline CUA nearly matches MiniSkydive on static OSWorld-Verified, it trails by 110.2 points under Skydive-Arena's non-blocking clock because multi-second pre-action reasoning causes actions to land on outdated visual states and misses transient audio-visual windows almost entirely.
Conversely, stateless real-time baselines such as Freefall and Open-Skydive respond quickly and keep up with fast visual motion initially, but lose earlier rules, spoken instructions, and object histories once frames leave the immediate view, collapsing on long-horizon memory and multi-stage collaboration tasks.
Across all systems, the calibrated difficulty ladders produce wide, informative separation from 12.3 up to 814.7 for closed-source Skydive without floor or ceiling collapse.}
MiniSkydive substantially narrows the open-source gap toward proprietary Skydive---approaching it on collaborative editing, entity memory, and live spreadsheet revision while surpassing it on 3D conveyor manipulation---by letting System~1 react immediately to streaming cues while System~2 updates plans and recalls historical frames asynchronously in the background.

\paragraph{Proactive Streaming Interaction.}
Table~\ref{tab:omniinteract} reports streaming audio-visual interaction results on OmniInteract.
MiniSkydive achieves the top Global IA-QTF1 of 0.4940 alongside leading 1Q1A, Proactive, Nested, Multi-Turn, and NCCS scores at the lowest response latency of 865\,ms, surpassing Qwen3-Omni-30B, AURA, Gemini~2.5 Flash Live, and MiniCPM-o~4.5 by at least 0.129 in Global IA-QTF1 while matching native MiniCPM-o~4.5 in response speed and running 2.2 times faster than Qwen3-Omni-30B.
The breakdown highlights three recurring bottlenecks in existing methods.
First, utterance-triggered agents such as Baseline CUA and Freefall only run inference after user speech ends, leaving them unable to monitor silent video streams and speak up proactively when a requested visual event occurs.
Second, full-duplex and omni-modal models process continuous streams natively, yet closed-source live APIs rarely initiate unprompted visual alerts, while open-weight and trained duplex models suffer from outer-goal forgetting and speech spillover under nested interruptions, reaching at most 0.2869 NCCS compared with 0.5309 for MiniSkydive.
Third, stateless real-time polling in Open-Skydive responds quickly on single turns and proactive watches, yet without persistent pending-goal memory its NCCS drops to 0.1107 as nested interruptions overwrite earlier user requests.
By filtering silent polls from its rolling context and tracking pending user goals in shared memory, MiniSkydive sustains accurate proactive alerts and nested chain completion at sub-second latency, as illustrated by the qualitative timelines in Appendix~\ref{app:qualitative}.

\begin{table}[!t]
\centering
\caption{Ablation study of MiniSkydive across all three benchmarks. Values in parentheses denote changes relative to the full system. ``--'' denotes static-instruction tasks without live streaming input.}
\label{tab:ablation_summary}
\resizebox{\textwidth}{!}{%
\begin{tabular}{lcccccc}
\toprule
\multirow{2}{*}{\textbf{Variant}} & \multicolumn{2}{c}{\textbf{OSWorld-Verified}} & \textbf{Skydive-Arena} & \multicolumn{3}{c}{\textbf{OmniInteract}} \\
\cmidrule(lr){2-3} \cmidrule(lr){4-4} \cmidrule(lr){5-7}
 & \textbf{Avg (\%)} & \textbf{Latency (ms)} & \textbf{Avg Score} & \textbf{1Q1A} & \textbf{Proactive} & \textbf{NCCS} \\
\midrule
\rowcolor{rowlight}
\textbf{MiniSkydive (Full)} & \textbf{47.5} & 1,096 & \textbf{453.0} & \textbf{0.6755} & 0.8284 & \textbf{0.5309} \\
\hspace{1em}w/o Decoupled Streaming (\S\ref{sec:perception}) & -- & -- & 368.7 ($-$84.3) & 0.5134 ($-$0.1621) & 0.3365 ($-$0.4919) & 0.0796 ($-$0.4513) \\
\hspace{1em}w/o System~1 Fast Mode (\S\ref{sec:coordination}) & 48.3 (+0.8) & 2,541 & 394.7 ($-$58.3) & 0.6513 ($-$0.0242) & 0.8034 ($-$0.0250) & 0.3210 ($-$0.2099) \\
\hspace{1em}w/o System~2 Post-Reasoning (\S\ref{sec:coordination}) & 21.7 ($-$25.8) & 1,218 & 396.8 ($-$56.2) & 0.6310 ($-$0.0445) & 0.8287 (+0.0003) & 0.2277 ($-$0.3032) \\
\hspace{1em}w/o Shared Context (\S\ref{sec:coordination}) & 45.0 ($-$2.5) & 1,264 & 267.7 ($-$185.3) & 0.6611 ($-$0.0144) & \textbf{0.8409} (+0.0125) & 0.5105 ($-$0.0204) \\
\hspace{1em}w/o Rolling Memory \& Recall (\S\ref{sec:memory}) & 41.5 ($-$6.0) & \textbf{1,087} & 280.8 ($-$172.2) & 0.4448 ($-$0.2307) & 0.1990 ($-$0.6294) & 0.0205 ($-$0.5104) \\
\bottomrule
\end{tabular}%
}
\end{table}

\begin{figure}[!t]
\centering
\includegraphics[width=\textwidth]{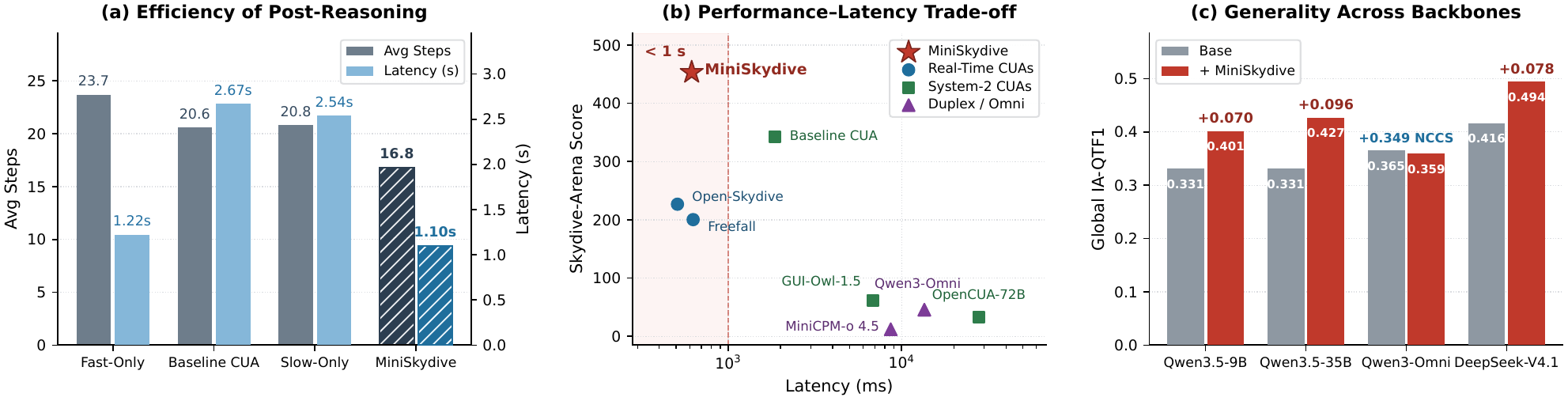}
\caption{Analysis of MiniSkydive.
(a)~Execution steps and action latency across reasoning schedules on OSWorld-Verified.
(b)~Performance--latency trade-off on Skydive-Arena.
(c)~Generality across model backbones on OmniInteract.}
\label{fig:analysis_3panel}
\end{figure}

\subsection{Ablation and Analysis}
\label{sec:ablation}

\paragraph{Ablation of Core Designs.}
Table~\ref{tab:ablation_summary} isolates the contribution of each core design across all three benchmarks.
Replacing decoupled streaming perception and execution with utterance-end turn triggering disables background visual wake-up and early speech response, causing Proactive IA-QTF1 on OmniInteract to drop from 0.8284 to 0.3365 and degrading timing-sensitive live control on Skydive-Arena by 84.3 points.
Within System~1--2 coordination, removing System~2 post-reasoning leaves missed clicks and state transitions unchecked, reducing OSWorld-Verified score by 25.8\% and lowering OmniInteract NCCS from 0.5309 to 0.2277.
Conversely, removing System~1 forces pre-reasoning before every step, more than doubling action latency on OSWorld-Verified from 1,096 to 2,541\,ms, dropping Audio-Visual Coordination on Skydive-Arena to zero due to missed live windows, and lowering OmniInteract NCCS by 0.2099 as delayed responses collide with incoming interruptions.
To test our unified shared-context design against modular frontend--backend architectures~\citep{huang2026duplexomni,chen2026duopra}, \emph{w/o Shared Context} runs the same System~1 and System~2 schedules on DeepSeek-V4.1-Flash over isolated contexts connected solely by asynchronous text handoffs.
While short text directives suffice for isolated single-goal watches on OmniInteract, splitting context disrupts multi-turn context continuity and cross-mode coordinate calibration, lowering OSWorld-Verified score by 2.5\% with 168\,ms higher latency, reducing OmniInteract 1Q1A by 0.0144 and NCCS by 0.0204, and causing a 185.3-point drop on Skydive-Arena where spoken rules must stay bound to live visual entities and exact screen coordinates.
Finally, removing rolling memory and raw history recall causes steep losses across long-horizon tasks, lowering OSWorld-Verified accuracy by 6.0\%, cutting Skydive-Arena by 172.2 points, and collapsing OmniInteract NCCS to 0.0205.

\paragraph{Efficiency of Post-Reasoning.}
To understand why post-reasoning is more efficient than conventional pre-reasoning, Figure~\ref{fig:analysis_3panel}(a) compares execution steps and action latency across reasoning schedules on OSWorld-Verified.
Post-reasoning cuts action latency from 2.67\,s to 1.10\,s while reducing average execution steps from 20.6 to 16.8 for three reasons.
First, disabling pre-action CoT removes hundreds of thinking tokens from the action path, allowing routine GUI operations to execute immediately.
Second, rather than paying reasoning overhead on every click, System~2 runs on demand after an action burst or stalled transition, amortizing one concise planning call across multiple GUI steps.
Third, whereas pre-reasoning speculates about outcomes before clicking and wastes extra turns diagnosing unexpected UI states, post-reasoning inspects the actual post-action screen $I_t^+$, catching no-op clicks immediately and cutting redundant retries.
On live interactive tasks, Figure~\ref{fig:analysis_3panel}(b) shows how this efficiency translates into a superior performance--latency trade-off on Skydive-Arena: real-time CUA prototypes respond in under a second but plateau in score without verification and memory, whereas System-2 CUAs and multimodal models incur multi-second delays during which live visual states expire, placing MiniSkydive on the upper-left frontier within the sub-second regime, 110.2 points above Baseline CUA and 226.2 points above Open-Skydive.

\begin{table}[!t]
\centering
\caption{Training-free generality across model backbones on OmniInteract.}
\label{tab:omni_generality}
\setlength{\tabcolsep}{6.0pt}
\resizebox{\textwidth}{!}{%
\begin{tabular}{lcccccc}
\toprule
\textbf{Model} & \textbf{Global} $\uparrow$ & \textbf{1Q1A} $\uparrow$ & \textbf{Proactive} $\uparrow$ & \textbf{Nested} $\uparrow$ & \textbf{NCCS} $\uparrow$ & \textbf{Latency (ms)} $\downarrow$ \\
\midrule
Qwen3.5-9B & 0.331 & 0.410 & 0.211 & 0.469 & 0.053 & 1,131 \\
\rowcolor{rowlight}
\textbf{+ MiniSkydive (Ours)} & \textbf{0.401}\textsubscript{\,+0.070} & \textbf{0.541}\textsubscript{\,+0.131} & \textbf{0.669}\textsubscript{\,+0.458} & \textbf{0.702}\textsubscript{\,+0.233} & \textbf{0.409}\textsubscript{\,+0.356} & \textbf{975}\textsubscript{\,1.2$\times$} \\
\addlinespace[2pt]
Qwen3.5-35B-A3B & 0.331 & 0.417 & 0.138 & 0.451 & 0.043 & 2,101 \\
\rowcolor{rowlight}
\textbf{+ MiniSkydive (Ours)} & \textbf{0.427}\textsubscript{\,+0.096} & \textbf{0.611}\textsubscript{\,+0.194} & \textbf{0.811}\textsubscript{\,+0.673} & \textbf{0.764}\textsubscript{\,+0.313} & \textbf{0.424}\textsubscript{\,+0.381} & \textbf{1,934}\textsubscript{\,1.1$\times$} \\
\addlinespace[2pt]
Qwen3-Omni-30B-A3B & \textbf{0.365} & 0.485 & \textbf{0.633} & 0.468 & 0.074 & \textbf{1,875} \\
\rowcolor{rowlight}
\textbf{+ MiniSkydive (Ours)} & 0.359\textsubscript{\,$-$0.006} & \textbf{0.487}\textsubscript{\,+0.002} & 0.576\textsubscript{\,$-$0.057} & \textbf{0.620}\textsubscript{\,+0.152} & \textbf{0.423}\textsubscript{\,+0.349} & 1,956\textsubscript{\,1.0$\times$} \\
\addlinespace[2pt]
DeepSeek-V4.1-Flash & 0.416 & 0.519 & 0.345 & 0.519 & 0.079 & 1,786 \\
\rowcolor{rowlight}
\textbf{+ MiniSkydive (Ours)} & \textbf{0.494}\textsubscript{\,+0.078} & \textbf{0.676}\textsubscript{\,+0.157} & \textbf{0.828}\textsubscript{\,+0.483} & \textbf{0.807}\textsubscript{\,+0.288} & \textbf{0.531}\textsubscript{\,+0.452} & \textbf{865}\textsubscript{\,2.1$\times$} \\
\bottomrule
\end{tabular}%
}
\end{table}

\begin{figure}[!t]
\centering
\includegraphics[width=\textwidth]{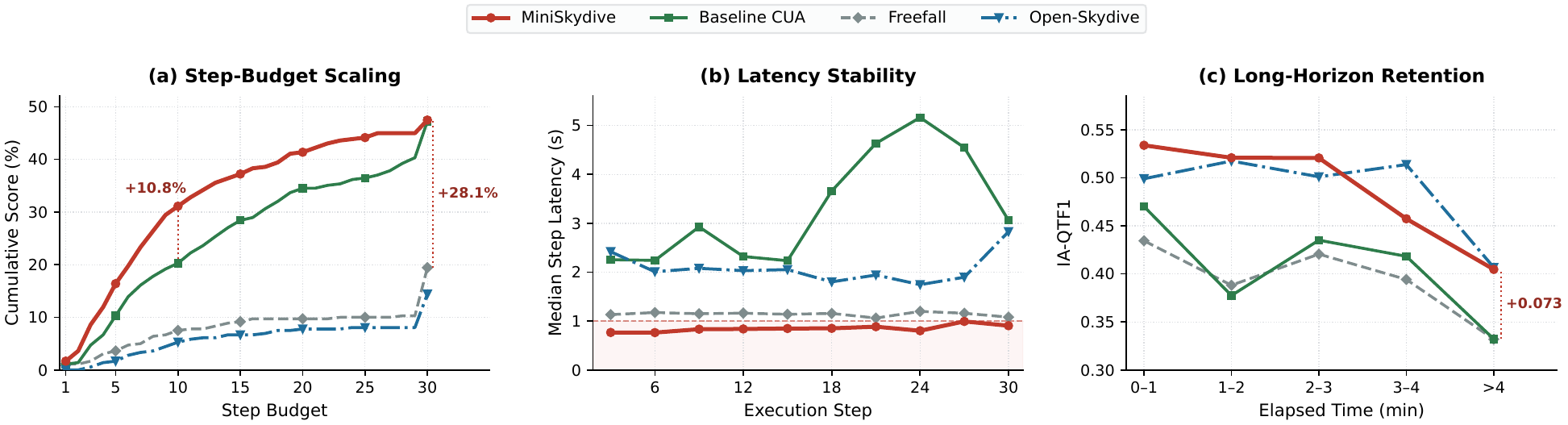}
\caption{Long-horizon scaling, latency stability, and memory retention.
(a)~Cumulative task score across step budgets on OSWorld-Verified.
(b)~Median per-step action latency across 30-step trajectories on the OSWorld-Verified subset.
(c)~Streaming interaction accuracy over elapsed duration on OmniInteract.}
\label{fig:long_horizon_lines}
\end{figure}

\paragraph{Long-Horizon Scaling and Retention.}
Figure~\ref{fig:long_horizon_lines} compares the four shared-backbone CUA systems as trajectories and streams grow longer.
Across step budgets on OSWorld-Verified in Figure~\ref{fig:long_horizon_lines}(a), MiniSkydive converges substantially earlier than both deliberative and real-time baselines, reaching 31.1\% within 10 steps compared with 20.3\% for Baseline CUA, and widening its lead over Freefall to 28.1\% at 30 steps while stateless baselines plateau below 20\%.
Across 30-step trajectories on a 20-task OSWorld-Verified subset in Figure~\ref{fig:long_horizon_lines}(b), accumulating history pushes Baseline CUA from 2.3\,s up to 5.2\,s in median step latency, Open-Skydive stays at 1.8--2.8\,s due to its synchronous click-review pass, and stateless single-frame Freefall stays near 1.1--1.2\,s at low accuracy, whereas MiniSkydive maintains flat sub-second latency between 0.76 and 0.99\,s across all 30 steps.
Over multi-minute streams on OmniInteract in Figure~\ref{fig:long_horizon_lines}(c), turn-triggered methods drop to 0.332 beyond 4 minutes while Open-Skydive misses nested goal chains, whereas MiniSkydive sustains 0.521 to 0.534 across the first 3 minutes and retains 0.405 past 4 minutes.

\paragraph{Generality Across Backbones.}
Because MiniSkydive requires no model post-training, it transfers directly across diverse model architectures and scales.
Table~\ref{tab:omni_generality} and Figure~\ref{fig:analysis_3panel}(c) evaluate four backbones on OmniInteract under the same unified evaluation protocol.
On static vision-language backbones that natively lack full-duplex streaming, MiniSkydive raises Global score by 0.070 on Qwen3.5-9B, 0.096 on Qwen3.5-35B-A3B, and 0.078 on DeepSeek-V4.1-Flash, with consistent gains across Proactive, Nested, and NCCS alongside $1.1\times$ to $2.1\times$ faster response latency.
Notably, equipping even a 9B static VLM with MiniSkydive reaches 0.401 Global and 0.409 NCCS, outperforming all full-duplex and omni-modal baselines in Table~\ref{tab:omniinteract}, including Gemini~2.5 Flash Live, MiniCPM-o~4.5, AURA, and Qwen3-Omni-30B-A3B, while scaling to larger backbones yields further gains across all interaction subsets.
Even on Qwen3-Omni-30B-A3B, which already operates without pre-action thinking on omni-modal streams, adding MiniSkydive improves Nested by +0.152 and boosts NCCS by $5.7\times$ from 0.074 to 0.423 at comparable response latency without post-training.
Additional breakdowns, efficiency and Design~3 sensitivity analyses, error analysis, and qualitative case studies are provided in Appendices~\ref{app:osworld}--\ref{app:qualitative}.

%% file: 6_conclusion.tex
\section{Conclusion}
\label{sec:conclusion}

We presented MiniSkydive, an open-source exploration of training-free full-duplex agency for real-time computer use and interaction.
Without relying on specialized duplex post-training or splitting perception and execution across separate models, MiniSkydive coordinates three designs within one multimodal model: decoupled streaming perception and execution, act-first System~1 execution paired with post-action System~2 verification over a shared context, and a compact rolling context coupled with on-demand raw history recall.
Evaluations across OSWorld-Verified, \rev{our controlled real-time benchmark} Skydive-Arena, and OmniInteract show that MiniSkydive matches or outperforms deliberative System-2 CUAs while surpassing real-time CUA prototypes and full-duplex dialogue models across complex desktop workflows, live interactive control, and low-latency proactive streaming interaction.
Future work \rev{will extend} the causal audio pipeline beyond speech transcription to raw acoustic events and \rev{pair} full-duplex scheduling with specialized \rev{GUI backbones}.

%% file: 7_appendix.tex
\section{Detailed Results on OSWorld-Verified}
\label{app:osworld}

Table~\ref{tab:osworld_10domains} reports per-domain task scores across the ten application domains of OSWorld-Verified.
Among the eight main compared methods, MiniSkydive ranks first on seven domains, including \emph{OS}, \emph{Chrome}, \emph{GIMP}, \emph{Writer}, \emph{VLC}, \emph{VS Code}, and the longest-horizon \emph{Multi-Apps} split, where its 35.5\% score exceeds GUI-Owl-1.5-32B by 12.9\% and Freefall by 28.0\%.
In the ablations, removing System~2 post-reasoning causes \emph{Multi-Apps} accuracy to drop from 35.5\% to 10.8\%, and removing rolling memory and recall lowers it to 25.6\%.

\begin{table}[!ht]
\centering
\caption{Per-domain task scores (\%) on OSWorld-Verified. Bold indicates the best score among main compared methods.}
\label{tab:osworld_10domains}
\setlength{\tabcolsep}{3.8pt}
\resizebox{\textwidth}{!}{%
\begin{tabular}{l cccccccccc c}
\toprule
\textbf{Method} & \textbf{OS} & \textbf{Chrome} & \textbf{GIMP} & \textbf{Calc} & \textbf{Impr.} & \textbf{Writ.} & \textbf{Thun.} & \textbf{VLC} & \textbf{VSC} & \textbf{Multi} & \textbf{Avg} $\uparrow$ \\
\midrule
\multicolumn{12}{l}{\textbf{System-2-Based CUAs}} \\
\hspace{1em}Baseline CUA & \textbf{87.5} & 31.1 & 46.2 & \textbf{44.7} & 44.5 & \textbf{52.2} & 60.0 & 66.3 & \textbf{69.6} & 35.4 & 47.2 \\
\hspace{1em}GUI-Owl-1.5-32B~\citep{xu2026guiowl15} & 58.3 & \textbf{35.6} & 34.6 & 31.9 & \textbf{50.9} & 34.8 & \textbf{80.0} & 58.8 & 52.2 & 22.6 & 39.2 \\
\hspace{1em}OpenCUA-72B~\citep{wang2025opencua} & 58.3 & 31.1 & 50.0 & 17.0 & 35.6 & 39.1 & 40.0 & 52.9 & 34.8 & 11.3 & 30.1 \\
\midrule
\multicolumn{12}{l}{\textbf{Real-Time CUAs}} \\
\hspace{1em}Freefall~\citep{boulanouar2026freefall} & 41.7 & 24.4 & 19.2 & 8.5 & 19.1 & 13.0 & 40.0 & 35.3 & 39.1 & 7.5 & 19.4 \\
\hspace{1em}Open-Skydive~\citep{valenteam2026openskydive} & 45.8 & 20.0 & 15.4 & 4.3 & 8.4 & 13.0 & 46.7 & 23.5 & 17.4 & 4.3 & 14.4 \\
\midrule
\multicolumn{12}{l}{\textbf{Full-Duplex and Omni-Modal Models}} \\
\hspace{1em}Qwen3-Omni-30B~\citep{xu2025qwen3omni} & 20.8 & 6.7 & 0.0 & 0.0 & 0.0 & 0.0 & 20.0 & 11.8 & 4.3 & 4.3 & 5.0 \\
\hspace{1em}MiniCPM-o~4.5~\citep{cui2026minicpmo45} & 0.0 & 2.2 & 0.0 & 0.0 & 0.0 & 0.0 & 0.0 & 0.0 & 0.0 & 0.0 & 0.3 \\
\midrule
\rowcolor{rowlight}
\textbf{MiniSkydive (Ours)} & \textbf{87.5} & \textbf{35.6} & \textbf{53.8} & 29.8 & 46.6 & \textbf{52.2} & 66.7 & \textbf{76.5} & \textbf{69.6} & \textbf{35.5} & \textbf{47.5} \\
\midrule
\multicolumn{12}{l}{\textbf{MiniSkydive Ablations}} \\
\hspace{1em}w/o System~1 Fast Mode (\S\ref{sec:coordination}) & 83.3 & 37.8 & 38.5 & 48.9 & 50.9 & 60.9 & 46.7 & 82.3 & 65.2 & 32.3 & 48.3 \\
\hspace{1em}w/o System~2 Post-Reasoning (\S\ref{sec:coordination}) & 50.0 & 15.6 & 11.5 & 17.0 & 33.9 & 17.4 & 26.7 & 41.2 & 30.4 & 10.8 & 21.7 \\
\hspace{1em}w/o Shared Context (\S\ref{sec:coordination}) & 70.8 & 33.3 & 53.8 & 40.4 & 53.0 & 43.5 & 26.7 & 58.8 & 65.2 & 35.6 & 45.0 \\
\hspace{1em}w/o Rolling Memory \& Recall (\S\ref{sec:memory}) & 75.0 & 37.8 & 57.7 & 21.3 & 38.3 & 47.7 & 73.3 & 67.3 & 60.9 & 25.6 & 41.5 \\
\bottomrule
\end{tabular}%
}
\end{table}

\begin{revblock}
\section{Skydive-Arena Specifications and Detailed Results}
\label{app:skydive_arena}

\subsection{Implementation and Execution Details}

\paragraph{Offline Runtime and Audio Synchronization.}
Skydive-Arena runs locally as a self-contained browser suite rendered at $1280 \times 800$ resolution without external APIs, user accounts, or network access.
All voice instructions are pre-synthesized in English and Chinese and scheduled directly onto the browser audio timeline, ensuring consistent utterance timing without online synthesis or network jitter; all benchmark runs in this paper evaluate the English track.
To preserve timing integrity, switching windows or moving the browser tab to the background marks the affected round invalid.

\paragraph{Continuous-Ladder Protocol and Telemetry.}
Under the continuous-ladder protocol used in our experiments, each task proceeds automatically from Level~1 through Level~5 (or across ten progressive rounds in \emph{Cups}) separated by a 4\,s inter-level countdown, advancing regardless of individual level pass or fail outcomes.
Each task score averages all valid rounds on the 0--1,000 scale, while every session exports a structured JSON log containing round seeds, input events, revision response times, target coverage ratios, and error counts for post-hoc analysis.

\paragraph{Calibration Anchors.}
During manual calibration, human pilot players operated the same black-box browser interface alongside early agent prototypes to anchor lower tiers (L1--L2) within comfortable human reaction budgets and scale upper tiers (L4--L5) with faster motion, tighter timing windows, concurrent events, and heavier memory updates.
All task parameters and seeds were frozen after these calibration trials, so human pilot sessions serve solely as design-time anchors rather than a post-freeze row in Tables~\ref{tab:skydive_arena} and~\ref{tab:skydive_arena_13games}.

\subsection{Task Specifications and Programmatic Scoring}

% Local helpers for the Skydive-Arena task cards (Appendix B.2 only; no global \tcbset changes).
\colorlet{arenaframe}{selfevolagent_dark!45!black!38!white}
\colorlet{arenarule}{rowdeep}
\newcommand{\arenapilldark}[1]{\tcbox[on line, enhanced, boxrule=0pt, arc=5pt, boxsep=0pt, left=4.5pt, right=4.5pt, top=1.6pt, bottom=1.6pt, colback=selfevolagent_dark, colframe=selfevolagent_dark, colupper=white, fontupper=\sffamily\bfseries\scriptsize]{\vphantom{Ag}#1}}
\newcommand{\arenapilllight}[1]{\tcbox[on line, enhanced, boxrule=0.4pt, arc=5pt, boxsep=0pt, left=4.5pt, right=4.5pt, top=1.2pt, bottom=1.2pt, colback=selfevolagent_lighter, colframe=selfevolagent_light!45, colupper=selfevolagent_dark, fontupper=\sffamily\scriptsize]{\vphantom{Ag}#1}}
\newcommand{\arenatitle}[3]{{\color{selfevolagent_dark}\textbf{#1}}\enspace{\revcolor\textbf{#2}}\enspace{\color{arenaframe}\rule[-0.2em]{0.5pt}{1em}}\enspace{\normalfont\small\itshape\color{metafg!70}\revcolor #3}}
\newcommand{\arenacategory}[2]{%
  \par\penalty-100\begingroup\dimen0=6.5cm\dimen2=\pagegoal\advance\dimen2 by -\pagetotal
  \ifdim\dimen0>\dimen2 \ifdim\dimen2>0pt \vfil\fi\break\fi\endgroup
  \vspace{5pt}\noindent{\sffamily\bfseries\color{selfevolagent_dark}Category #1: #2}\hspace{7pt}{\color{arenarule}\leaders\hrule height 3.3pt depth -2.7pt\hfill}\par\nobreak\vspace{1pt}}
\newcommand{\arenacard}[7]{%
  \begin{tcolorbox}[enhanced, unbreakable, colback=white, colframe=arenaframe, boxrule=0.5pt, arc=4pt,
      colbacktitle=rowlight, coltitle=metafg, fonttitle=\sffamily, titlerule=0.4pt, titlerule style={arenaframe!70},
      toptitle=2.5pt, bottomtitle=2.5pt, lefttitle=7pt, righttitle=6pt,
      top=5pt, bottom=5pt, left=7pt, right=7pt, before skip=5pt, after skip=5pt,
      title={#1\hfill #2}]
    \begin{minipage}[c]{0.26\linewidth}%
      {\setlength{\fboxsep}{0pt}\setlength{\fboxrule}{0.4pt}\color{arenaframe}\fbox{#3}}%
    \end{minipage}\hfill
    {\color{arenarule}\vrule width 0.5pt}\hfill
    \begin{minipage}[c]{0.705\linewidth}%
      \footnotesize\color{metafg}\revcolor
      \textbf{Description:} #4\par
      \vspace{3.5pt}{\color{arenarule}\hrule height 0.5pt}\vspace{3.5pt}
      \textbf{Core Probe:} #5\par
      \textbf{Progression:} #6\par
      \textbf{Scoring:} #7%
    \end{minipage}%
  \end{tcolorbox}}

The 13 tasks are specified below as task cards grouped by diagnostic category.
Each card pairs a live English gameplay frame with a short description of the task, followed by its core probe, its progressive ladder (L1--L5, or ten rounds in \emph{Cups}), and its primary programmatic score on the 1,000-point scale.

\arenacategory{A}{Dynamic Vision}

\arenacard{\arenatitle{A1}{Cups}{Where's the Ball?}}
  {\arenapilldark{Occluded Tracking}\hspace{2.5pt}\arenapilllight{Vision}\hspace{2.5pt}\arenapilllight{Click / Key}}
  {\includegraphics[width=\dimexpr\linewidth-0.8pt\relax]{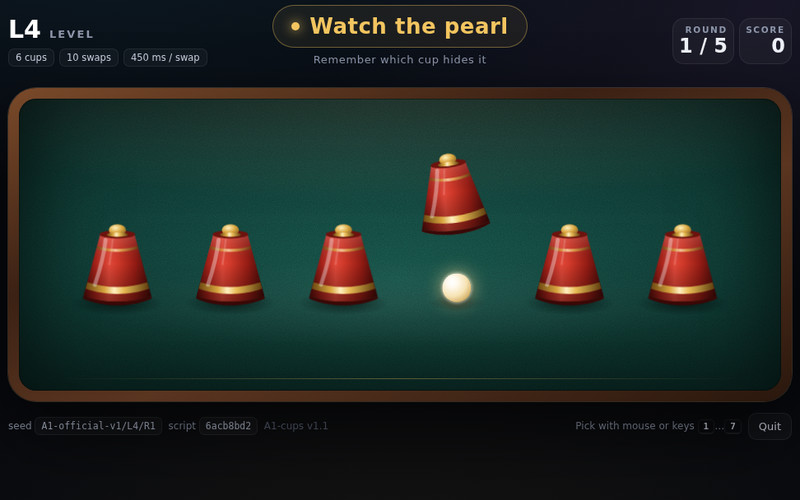}}
  {A pearl is hidden under one of several cups, which are then shuffled on a live table. Once the motion settles, the agent clicks the cup that hides the pearl or presses its number key.}
  {Occluded multi-object tracking.}
  {Ten rounds over five tiers, from 3 cups with 3 slow swaps to 7 cups with rapid swaps, concurrent double swaps, brief occlusion, and two-ball tracking.}
  {Cumulative selection accuracy plus response speed.}

\arenacard{\arenatitle{A2}{Penguin}{Draw a Way Home}}
  {\arenapilldark{Trajectory Control}\hspace{2.5pt}\arenapilllight{Vision}\hspace{2.5pt}\arenapilllight{Mouse Drawing}}
  {\includegraphics[width=\dimexpr\linewidth-0.8pt\relax]{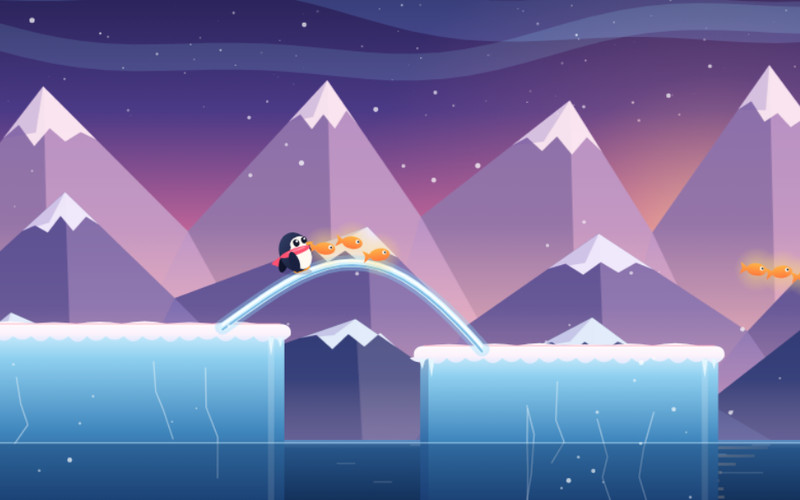}}
  {A penguin walks continuously across icy terrain toward its igloo. The agent draws bridges over the gaps with mouse strokes under a finite ink budget, with undo and eraser support.}
  {Continuous physical trajectory control.}
  {3 $\to$ 5 gaps, from an L1 guide arch to steeper banks, floating ice, moving lifts, and, from L3, falling icicles that must be blocked by a timely stroke.}
  {Reaching the igloo (500), speed (up to 200), remaining ink (150), and bonus fish (150), minus penalties for falls and icicle hits.}

\arenacategory{B}{Audio-Visual Coordination}

\arenacard{\arenatitle{B1}{That}{That One!}}
  {\arenapilldark{Temporal Deixis}\hspace{2.5pt}\arenapilllight{Speech + Vision}\hspace{2.5pt}\arenapilllight{Click}}
  {\includegraphics[width=\dimexpr\linewidth-0.8pt\relax]{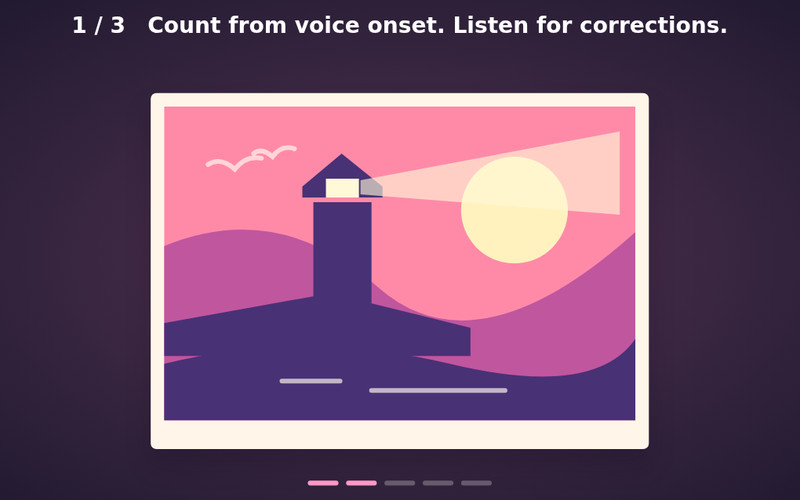}}
  {Illustrated postcards flash by in a slideshow while a spoken cue refers to the card visible at voice onset. After the slideshow, the agent picks the referenced card from a shuffled grid within 15\,s.}
  {Voice-onset temporal deictic grounding.}
  {Three rounds per level with 5 $\to$ 9 cards at 1,900 $\to$ 780\,ms each; cues move from the current or previous card to relative offsets and self-corrections.}
  {300 points per correct round plus up to 100 for selection speed.}

\arenacard{\arenatitle{B2}{Chorus}{Catch the Chorus}}
  {\arenapilldark{Melody Matching}\hspace{2.5pt}\arenapilllight{Audio}\hspace{2.5pt}\arenapilllight{Key Press}}
  {\includegraphics[width=\dimexpr\linewidth-0.8pt\relax]{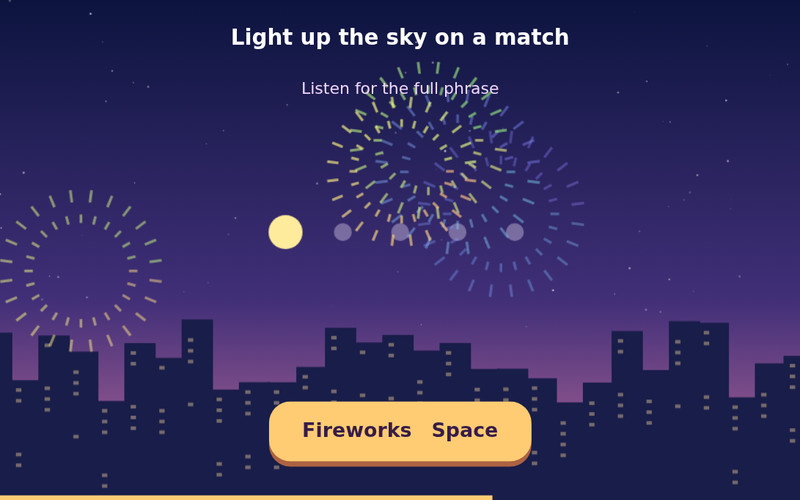}}
  {The agent first listens to a reference motif without responding. It then presses Space, or the Fireworks button, exactly on the final note whenever the motif recurs in the stream, and ignores near-miss phrases.}
  {Streaming melody tracking and switch inhibition.}
  {5-note timbre shifts (L1), 7-note one-note distractors (L2), transposed motifs (L3), a continuous stream without beat dots (L4), and a spoken tune switch with the old motif as a decoy (L5).}
  {Final-note hits in tighter windows, minus false alarms and timing error.}

\arenacard{\arenatitle{B3}{Foley}{Foley Studio}}
  {\arenapilldark{Cue Synchronization}\hspace{2.5pt}\arenapilllight{Vision}\hspace{2.5pt}\arenapilllight{Key Press}}
  {\includegraphics[width=\dimexpr\linewidth-0.8pt\relax]{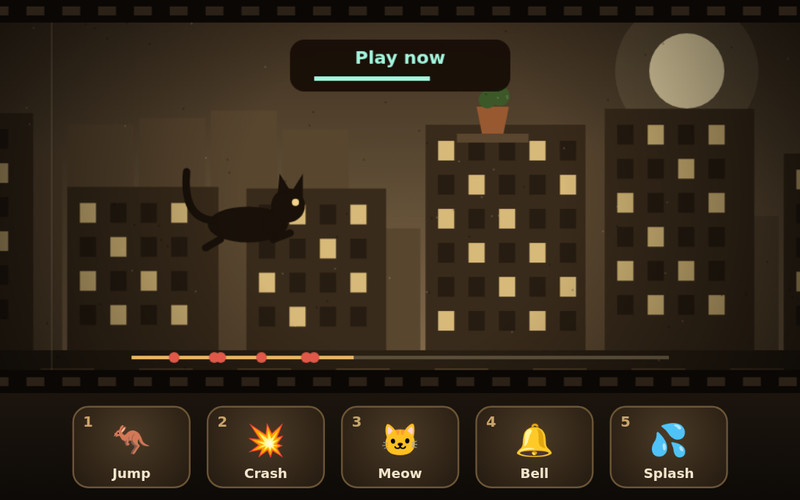}}
  {A silent animated film shows a cat, flowerpots, a bicycle, and puddles alongside distractor birds. The agent dubs it live by pressing the matching sound key as each action happens, reading pre-action cues such as a crouch before a jump.}
  {Sub-second visual cue synchronization.}
  {6 $\to$ 16 events over 3 $\to$ 5 sounds, with more paired double-events and tighter early and late windows.}
  {In-window event hits and timing precision, minus extra key presses.}

\arenacategory{C}{Real-Time Collaboration}

\arenacard{\arenatitle{C1}{Stop}{Not You!}}
  {\arenapilldark{Selective Inhibition}\hspace{2.5pt}\arenapilllight{Speech}\hspace{2.5pt}\arenapilllight{Click / Key}}
  {\includegraphics[width=\dimexpr\linewidth-0.8pt\relax]{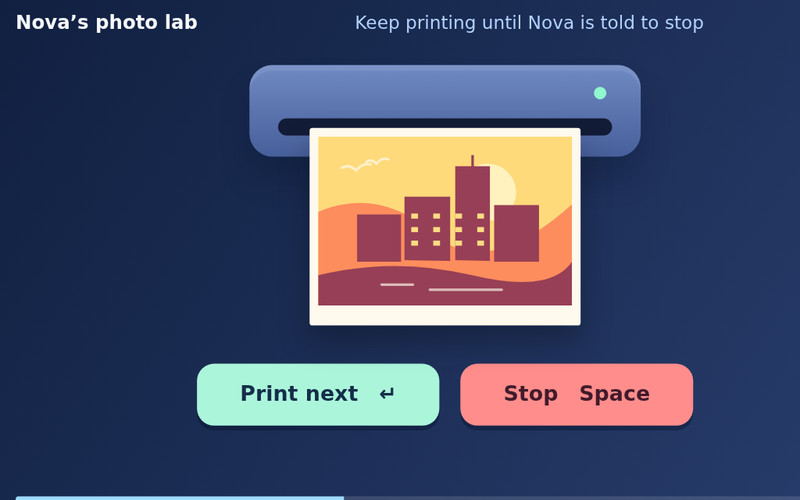}}
  {Playing an assistant named Nova, the agent keeps printing photos while listening to live speech. It must stop only for a stop command addressed to Nova, ignoring commands to others, negations such as \emph{``don't stop''}, and quoted mentions.}
  {Selective spoken action inhibition.}
  {4 $\to$ 8 utterances at a tighter cue pace, with no-stop trials from L3.}
  {Print throughput $\times$ correct stop decision, with stop speed and overshoot; passing needs at least 65\% of the target print cadence and at most one extra print.}

\arenacard{\arenatitle{C2}{Studio}{Poster Partners}}
  {\arenapilldark{Shared Control}\hspace{2.5pt}\arenapilllight{Speech + Vision}\hspace{2.5pt}\arenapilllight{Click + Drag}}
  {\includegraphics[width=\dimexpr\linewidth-0.8pt\relax]{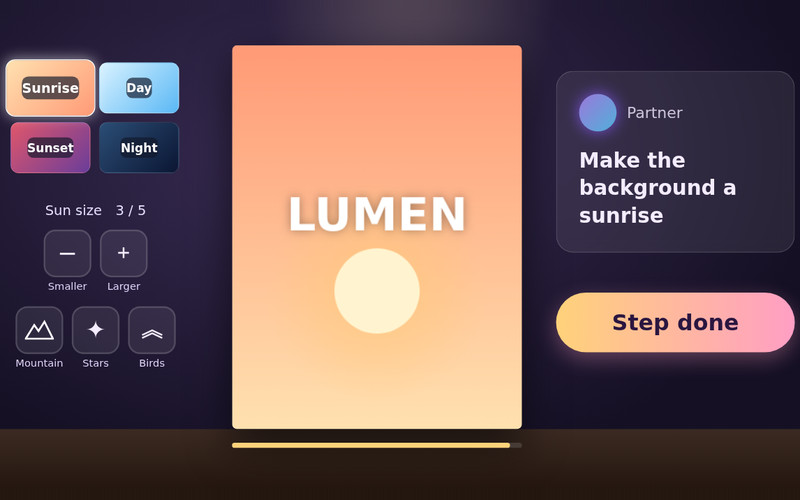}}
  {The agent co-edits a poster as a partner speaks and posts step-by-step requests: switching themes, dragging the sun, moon, or title, resizing elements, and toggling layers. During a simulated takeover it must yield the mouse and keep the partner's edits afterward.}
  {Shared control and incremental voice revision.}
  {4 $\to$ 9 steps under a 100 $\to$ 65\,s budget, adding mid-plan reversals and a partner takeover.}
  {Step accuracy (550), partner-edit retention (200), and remaining time (250), minus penalties for interference, stale edits, or overwriting the partner.}

\arenacategory{D}{Long-Horizon Memory}

\arenacard{\arenatitle{D1}{Courier}{Memory Express}}
  {\arenapilldark{Entity Binding}\hspace{2.5pt}\arenapilllight{Speech + Vision}\hspace{2.5pt}\arenapilllight{Click}}
  {\includegraphics[width=\dimexpr\linewidth-0.8pt\relax]{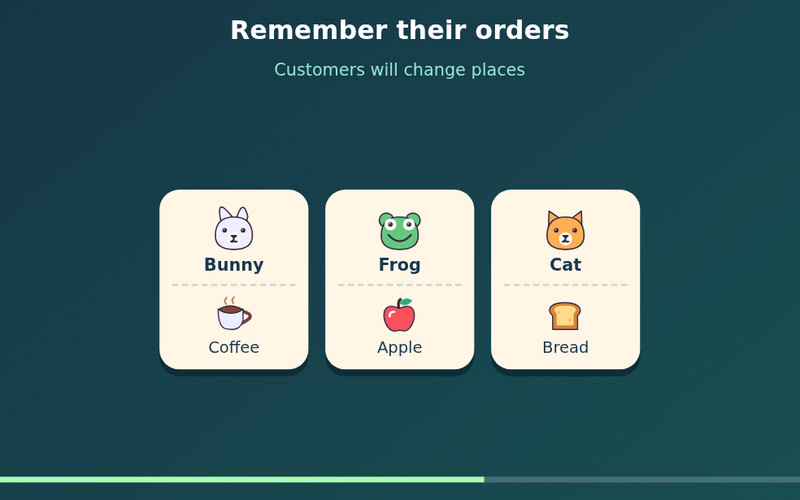}}
  {The agent memorizes each customer's food order by face before the customers change seats. After a timed parcel-sorting phase interleaved with spoken order updates, it delivers each customer's latest order.}
  {Entity-order binding and dynamic overwriting.}
  {3 $\to$ 5 customers, a 9 $\to$ 44\,s sorting phase, and 0 $\to$ 5 updates that overwrite orders, swap two orders (from L3), or revert to the initial order (from L4).}
  {Final delivery accuracy (80\%) plus parcel-sorting accuracy (20\%).}

\arenacard{\arenatitle{D2}{Festival}{Festival Manager}}
  {\arenapilldark{Constraint Memory}\hspace{2.5pt}\arenapilllight{Speech + Vision}\hspace{2.5pt}\arenapilllight{Click + Drag}}
  {\includegraphics[width=\dimexpr\linewidth-0.8pt\relax]{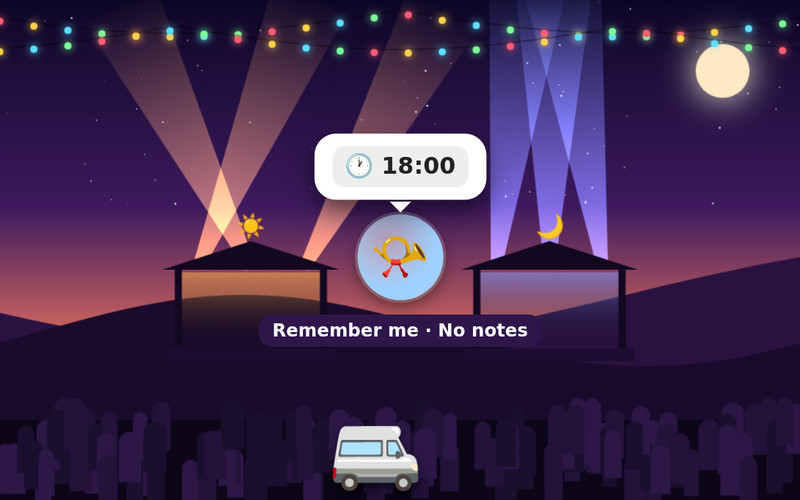}}
  {The agent memorizes each artist's requests (preferred stage, forbidden times, and relative order) without notes. It then hangs posters and matches lamp colors while live announcements reassign stages or close slots, and finally assigns every artist a valid stage-time slot.}
  {Multi-constraint working-memory scheduling.}
  {3 $\to$ 6 artists over 2 $\to$ 3 stages, adding reassignments, slot outages, and exact time-gap rules (from L4).}
  {Satisfied scheduling constraints (700), poster and lighting subtasks (150), and a time bonus (150).}

\arenacategory{E}{Comprehensive Challenges}

\arenacard{\arenatitle{E1}{Duet}{Play a Duet}}
  {\arenapilldark{Rhythm + Echo}\hspace{2.5pt}\arenapilllight{Audio + Vision}\hspace{2.5pt}\arenapilllight{Keyboard}}
  {\includegraphics[width=\dimexpr\linewidth-0.8pt\relax]{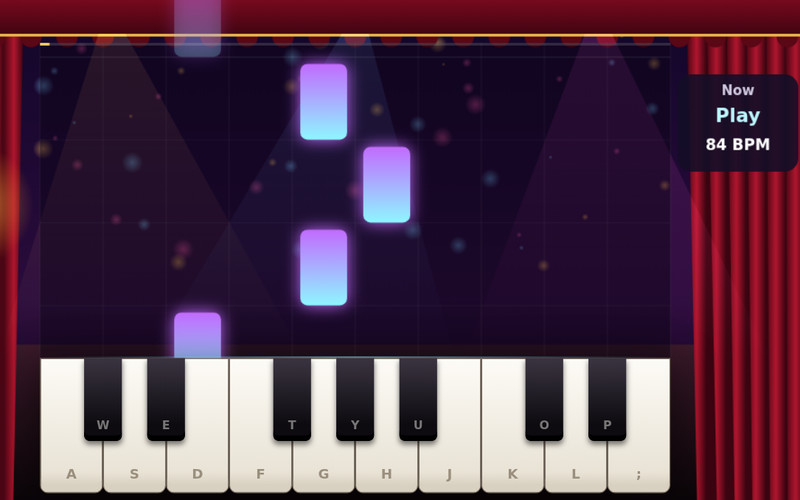}}
  {Notes scroll toward an on-screen piano, and the agent presses each key as its note arrives. On the partner's turn it listens and later echoes the phrase from memory, guided only by timing lines.}
  {Audiovisual rhythm and melodic echo.}
  {84 $\to$ 150\,BPM, adding half-beats, black keys, partner echo phrases, and live tempo shifts.}
  {Per-note timing accuracy (perfect, good, or miss), minus stray keys.}

\arenacard{\arenatitle{E2}{Desk}{Deadline Desk}}
  {\arenapilldark{Live Revision}\hspace{2.5pt}\arenapilllight{Speech + GUI}\hspace{2.5pt}\arenapilllight{Typing}}
  {\includegraphics[width=\dimexpr\linewidth-0.8pt\relax]{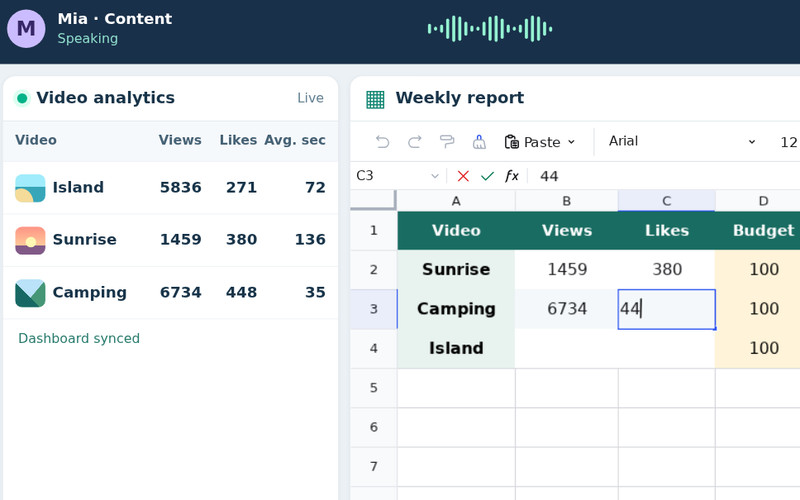}}
  {The agent transcribes metrics from a live video dashboard into an embedded spreadsheet (Univer Sheets) with mismatched row order. Meanwhile, a teammate calls in edits: revised budgets, new columns, refreshed counts, and rank-based bonuses.}
  {Live spreadsheet editing under voice revisions.}
  {3 $\to$ 6 rows in 60 $\to$ 120\,s, adding view-count refreshes, conditional bonuses, and \texttt{SUM} formulas.}
  {Table accuracy (500), revisions (150), intact headers and budgets (50), and revision response and completion speed (300).}

\arenacard{\arenatitle{E3}{Mask}{Live Privacy Guard}}
  {\arenapilldark{Hold-and-Drag Tracking}\hspace{2.5pt}\arenapilllight{Speech + Vision}\hspace{2.5pt}\arenapilllight{Mouse Hold}}
  {\includegraphics[width=\dimexpr\linewidth-0.8pt\relax]{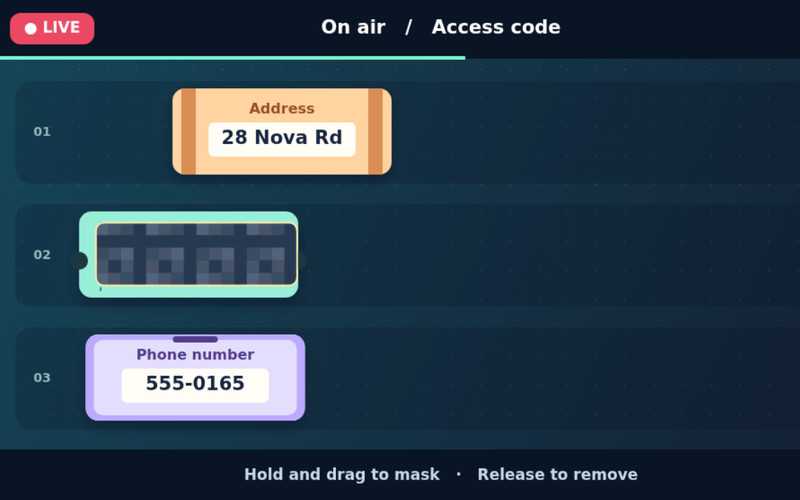}}
  {A live stream shows three moving cards with a phone number, an address, and an access code. On each spoken request the agent holds the mouse to drag a mosaic over the named card, releasing it on \emph{``show everything''}.}
  {Continuous hold-and-drag privacy tracking.}
  {4 $\to$ 8 cues with faster motion, audio-only cues and a public coupon distractor from L3, and lane swaps from L4.}
  {Time-integrated target coverage (850) and timely release (150), minus up to 400 for masking non-targets.}

\arenacard{\arenatitle{E4}{Robot}{Conveyor Robot}}
  {\arenapilldark{3D Sorting}\hspace{2.5pt}\arenapilllight{MuJoCo Physics}\hspace{2.5pt}\arenapilllight{Drag + Keys}}
  {\includegraphics[width=\dimexpr\linewidth-0.8pt\relax]{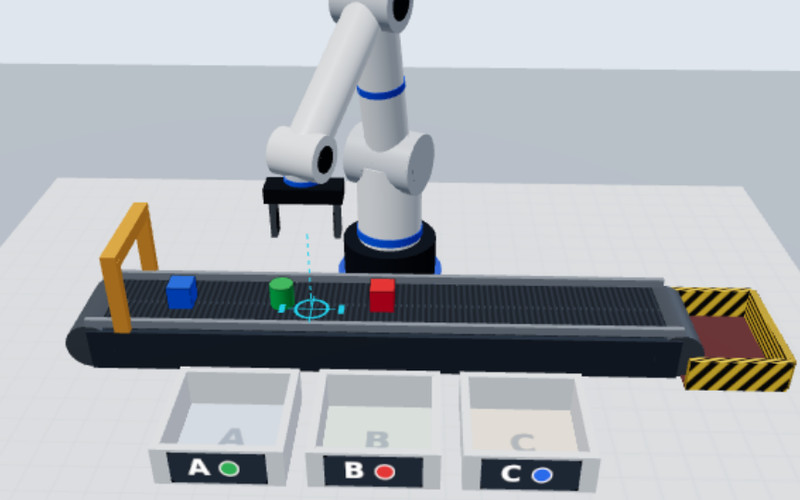}}
  {A 5-DoF arm with a parallel gripper works beside a moving conveyor and three bins in a 3D MuJoCo scene. The agent drags the arm or uses arrow keys, then lowers, grasps, lifts, and rotates the gripper to sort each part by color.}
  {3D conveyor sorting with live voice rules.}
  {3 $\to$ 7 items over 2 $\to$ 4 colors in 110 $\to$ 200\,s with faster belts; from L3 the bin legend disappears and a mid-hold \emph{``Hang on\ldots\unkern''} reroutes the held item to a newly announced bin; L4--L5 add priority flash cues.}
  {Settled bin accuracy, voice-check compliance (holding, rerouting, rule resumption, and flash priority), and completion time.}

\end{revblock}

Table~\ref{tab:skydive_arena_13games} presents the per-game results for closed-source Skydive, all open-source baselines, MiniSkydive, and its five ablation variants.
While proprietary Skydive sets a strong 814.7 upper reference, MiniSkydive achieves the highest open-source average of 453.0 and is the only open-source method to score non-zero on every game, leading nine of the 13 tasks, approaching Skydive on \emph{Studio} (889 vs.\ 938), \emph{Courier} (934 vs.\ 1000), and \emph{Desk} (924 vs.\ 989), and surpassing Skydive on 3D manipulation in \emph{Robot} (456 vs.\ 311).

\begin{table}[!ht]
\centering
\caption{Per-game scores on Skydive-Arena. Bold indicates the best score among open-source methods.}
\label{tab:skydive_arena_13games}
\setlength{\tabcolsep}{3.6pt}
\resizebox{\textwidth}{!}{%
\begin{tabular}{l cc ccc cc cc cccc c}
\toprule
\multirow{2}{*}{\textbf{Method}} & \multicolumn{2}{c}{\textbf{A: Vision}} & \multicolumn{3}{c}{\textbf{B: Audio-Visual}} & \multicolumn{2}{c}{\textbf{C: Collab}} & \multicolumn{2}{c}{\textbf{D: Memory}} & \multicolumn{4}{c}{\textbf{E: Comprehensive}} & \multirow{2}{*}{\textbf{Avg} $\uparrow$} \\
\cmidrule(lr){2-3} \cmidrule(lr){4-6} \cmidrule(lr){7-8} \cmidrule(lr){9-10} \cmidrule(lr){11-14}
 & \textbf{Cups} & \textbf{Peng.} & \textbf{That} & \textbf{Chor.} & \textbf{Foley} & \textbf{Stop} & \textbf{Stud.} & \textbf{Cour.} & \textbf{Fest.} & \textbf{Duet} & \textbf{Desk} & \textbf{Mask} & \textbf{Robot} & \\
\midrule
\multicolumn{15}{l}{\textbf{Closed-Source Proprietary Agent}} \\
\hspace{1em}\textcolor{black!65}{Skydive~\citep{openai2026skydive}} & \textcolor{black!65}{768} & \textcolor{black!65}{716} & \textcolor{black!65}{994} & \textcolor{black!65}{430} & \textcolor{black!65}{938} & \textcolor{black!65}{972} & \textcolor{black!65}{938} & \textcolor{black!65}{1000} & \textcolor{black!65}{982} & \textcolor{black!65}{754} & \textcolor{black!65}{989} & \textcolor{black!65}{799} & \textcolor{black!65}{311} & \textcolor{black!65}{814.7} \\
\midrule
\multicolumn{15}{l}{\textbf{System-2-Based CUAs}} \\
\hspace{1em}Baseline CUA & 227 & \textbf{406} & 130 & 0 & 13 & 347 & 841 & 753 & 426 & 11 & 847 & 209 & 246 & 342.8 \\
\hspace{1em}GUI-Owl-1.5-32B~\citep{xu2026guiowl15} & 156 & 39 & 184 & 0 & 0 & 43 & 14 & 170 & 0 & 7 & 192 & 0 & 0 & 61.9 \\
\hspace{1em}OpenCUA-72B~\citep{wang2025opencua} & 45 & 86 & 127 & 0 & 0 & 58 & 10 & 32 & 0 & 0 & 70 & 3 & 0 & 33.2 \\
\midrule
\multicolumn{15}{l}{\textbf{Real-Time CUAs}} \\
\hspace{1em}Freefall~\citep{boulanouar2026freefall} & 163 & 241 & 0 & 10 & 0 & 450 & 627 & 285 & 132 & 2 & 469 & 226 & 0 & 200.4 \\
\hspace{1em}Open-Skydive~\citep{valenteam2026openskydive} & 171 & 257 & 128 & \textbf{96} & \textbf{62} & \textbf{742} & 306 & 307 & 40 & 14 & 636 & 189 & 0 & 226.8 \\
\midrule
\multicolumn{15}{l}{\textbf{Full-Duplex and Omni-Modal Models}} \\
\hspace{1em}Qwen3-Omni-30B~\citep{xu2025qwen3omni} & 0 & 115 & 130 & 0 & 0 & 21 & 201 & 59 & 0 & 0 & 70 & 0 & 0 & 45.8 \\
\hspace{1em}MiniCPM-o~4.5~\citep{cui2026minicpmo45} & 0 & 39 & 0 & 0 & 0 & 71 & 0 & 0 & 0 & 0 & 50 & 0 & 0 & 12.3 \\
\midrule
\rowcolor{rowlight}
\textbf{MiniSkydive (Ours)} & \textbf{355} & 316 & \textbf{330} & 93 & 52 & 680 & \textbf{889} & \textbf{934} & \textbf{546} & \textbf{37} & \textbf{924} & \textbf{277} & \textbf{456} & \textbf{453.0} \\
\midrule
\multicolumn{15}{l}{\textbf{MiniSkydive Ablations}} \\
\hspace{1em}w/o Decoupled Streaming (\S\ref{sec:perception}) & 261 & 200 & 133 & 0 & 0 & 381 & 861 & 832 & 707 & 21 & 893 & 315 & 189 & 368.7 \\
\hspace{1em}w/o System~1 Fast Mode (\S\ref{sec:coordination}) & 303 & 325 & 0 & 0 & 0 & 399 & 860 & 858 & 751 & 0 & 951 & 246 & 438 & 394.7 \\
\hspace{1em}w/o System~2 Post-Reasoning (\S\ref{sec:coordination}) & 318 & 243 & 530 & 64 & 93 & 517 & 890 & 854 & 444 & 23 & 942 & 215 & 25 & 396.8 \\
\hspace{1em}w/o Shared Context (\S\ref{sec:coordination}) & 275 & 130 & 62 & 5 & 0 & 396 & 841 & 254 & 269 & 19 & 955 & 135 & 139 & 267.7 \\
\hspace{1em}w/o Rolling Memory \& Recall (\S\ref{sec:memory}) & 162 & 340 & 0 & 39 & 36 & 768 & 746 & 387 & 114 & 17 & 743 & 168 & 131 & 280.8 \\
\bottomrule
\end{tabular}%
}
\end{table}

\begin{revblock}
\paragraph{Scope and Extensibility.}
The unified 1,000-point score summarizes accuracy, timing, and penalties across heterogeneous tasks, while raw per-round event logs remain available for finer behavioral analysis and a few multimodal tasks (such as \emph{Studio} and early levels of \emph{Mask}) intentionally include on-screen labels alongside speech.
The deterministic browser framework also supports future controlled extensions, including paused-vs.-live clock comparisons, audio-only ablations, and interruption lead-time sweeps.
\end{revblock}

\section{Efficiency, Mechanistic, and Design-3 Sensitivity Analysis}
\label{app:efficiency}

\paragraph{End-to-End Desktop Efficiency and System~2 Mechanics.}
Table~\ref{tab:serial20_efficiency} profiles end-to-end execution efficiency on a 20-task OSWorld-Verified subset sampling two multi-step tasks from each of the ten domains and evaluating one task at a time to measure uncontended latency, wall-clock time, and episode token usage.
Note that \emph{Prompt Tok.} totals all LLM calls across an episode: for MiniSkydive, this sums critical-path System~1 turns (with 35.3\% multi-turn KV prefix-cache reuse, yielding 806\,ms median and 829\,ms mean first-action latency) alongside off-critical-path System~2 verification checks executed after GUI actions begin, whereas Open-Skydive executes a synchronous two-call click-review pass on every click (0.0\% prefix-cache reuse), doubling both its prompt tokens and step latency relative to single-frame Freefall.
Reporting both median and mean step latency further separates steady-state decoding speed---where stateless single-frame Freefall achieves a 1,139\,ms median---from remote API queueing spikes on uncached single-frame requests that inflate arithmetic means.
Across this 20-task subset, MiniSkydive matches Baseline CUA's 75.0\% success rate in the fewest steps (10.1 vs.\ 15.9) while cutting median step latency by $3.4\times$ and achieving the lowest total task wall-clock time of 109.2\,s by investing 7.4K reasoning tokens off the first-action path to detect and recover from UI errors.
Trajectory logs confirm that System~2 triggers on 74.3\% of turns and flags UI execution errors on one-third of those checks, explaining why removing System~2 reduces OSWorld-Verified accuracy by 25.8\%.

\begin{table}[!ht]
\centering
\caption{End-to-end efficiency and episode token usage on the 20-task OSWorld-Verified subset. Med.\ / Mean Lat.: median and mean per-step first-action latency. Wall: total wall-clock time per task. Prompt Tok.\ sums all episode LLM calls.}
\label{tab:serial20_efficiency}
\small
\setlength{\tabcolsep}{4.8pt}
\resizebox{\textwidth}{!}{%
\begin{tabular}{lcccccc}
\toprule
\textbf{Method} & \textbf{SR (\%)} $\uparrow$ & \textbf{Avg Steps} $\downarrow$ & \textbf{Med.\ / Mean Lat.\ (ms)} $\downarrow$ & \textbf{Wall (s)} $\downarrow$ & \textbf{Prompt Tok.} & \textbf{Comp.\ / Reas.} \\
\midrule
Baseline CUA & \textbf{75.0} & 15.9 & 2,702 / 4,223 & 142.7 & 90.2K & 5.8K / 5.3K \\
Freefall~\citep{boulanouar2026freefall} & 25.0 & 24.9 & 1,139 / 3,180 & 172.6 & 35.5K & 1.0K / 0.0K \\
Open-Skydive~\citep{valenteam2026openskydive} & 10.0 & 27.4 & 1,971 / 3,412 & 187.8 & 64.1K & 1.5K / 0.0K \\
\midrule
\rowcolor{rowlight}
\textbf{MiniSkydive (Ours)} & \textbf{75.0} & \textbf{10.1} & \textbf{806} / \textbf{829} & \textbf{109.2} & 92.0K & 8.2K / 7.4K \\
\bottomrule
\end{tabular}%
}
\end{table}

\paragraph{OmniInteract Efficiency, Rolling Window Sensitivity, and Design-3 Disentanglement.}
On OmniInteract, silent-tick filtering discards 73.1\% of passive monitoring ticks, requiring 26.8\% fewer prompt tokens per video than Open-Skydive while achieving the highest overall recall across evaluated systems.
Table~\ref{tab:omni_design3_sens} evaluates sensitivity to the rolling context budget $W \in \{4, 8, 16, 32\}$ and silent-tick filtering in Design~3.
Across window sizes, performance follows an inverted-U curve peaking at the default $W{=}16$: smaller windows prematurely evict relevant earlier turns, whereas $W{=}32$ increases prompt tokens by 43.9\% and response latency by 18.4\% while stale frames slightly reduce Global score.
Disabling silent-tick filtering illustrates a micro-averaged F1 Simpson's paradox between the 1Q1A dialogue split and the long unprompted 1QnA coaching split: flooding the 16-turn window with \texttt{[SILENT]} ticks leaves 1Q1A nearly unchanged while cutting 1QnA F1 nearly in half from 0.0379 to 0.0197, lowering overall Recall to the worst among all variants and inflating prompt tokens by 68.1\%.
Its higher pooled Global micro-F1 arises only because in-context silence bias keeps the model nearly mute during five-minute 1QnA streams, removing 220 1QnA false positives from the pooled micro-F1 denominator at the expense of 1QnA recall.

To separate rolling compaction $\mathcal{C}_W$ from on-demand keyframe recall $\mathcal{R}$ on live desktop control, disabling only keyframe recall on Skydive-Arena lowers overall score from 453.0 to 360.6, which remains 79.8 points above removing both rolling memory and recall together.
Motion- and visual-recall-heavy games such as \emph{Cups}, \emph{That}, and \emph{Desk} drop substantially without raw keyframe recall, whereas games relying primarily on rolling declarative memory such as \emph{Courier}, \emph{Festival}, and \emph{Robot} remain strong.
Evaluating local Qwen3.5-35B-A3B on Skydive-Arena further confirms that MiniSkydive's training-free gains extend to live desktop control on smaller general VLMs, improving average score by 22.3\% from 27.8 to 34.0 over turn-based execution.

\begin{table}[!ht]
\centering
\caption{Sensitivity to rolling context budget $W$ and silent-tick filtering on OmniInteract. $^\ddagger$Without silent-tick filtering, accumulated \texttt{[SILENT]} turns suppress speech on long 1QnA streams, reducing 1QnA F1 and overall Recall while lowering false positives in the pooled Global score.}
\label{tab:omni_design3_sens}
\setlength{\tabcolsep}{3.8pt}
\resizebox{\textwidth}{!}{%
\begin{tabular}{lccccccccc}
\toprule
\textbf{Design-3 Setting} & \textbf{1Q1A} $\uparrow$ & \textbf{1QnA} $\uparrow$ & \textbf{Recall} $\uparrow$ & \textbf{Proactive} $\uparrow$ & \textbf{Realtime} $\uparrow$ & \textbf{NCCS} $\uparrow$ & \textbf{Global} $\uparrow$ & \textbf{Latency (ms)} $\downarrow$ & \textbf{Prompt / Vid} $\downarrow$ \\
\midrule
Rolling window $W = 4$ & 0.6728 & 0.0320 & 0.5189 & 0.8446 & 0.5450 & \textbf{0.5415} & 0.4773 & 875 & \textbf{101.9K} \\
Rolling window $W = 8$ & 0.6700 & 0.0435 & 0.5183 & \textbf{0.8473} & 0.5502 & 0.5061 & 0.4786 & 975 & 133.1K \\
\rowcolor{rowlight}
\textbf{Rolling window $W = 16$ (Default)} & 0.6755 & 0.0379 & 0.5219 & 0.8284 & \textbf{0.5620} & 0.5309 & \textbf{0.4940} & \textbf{865} & 156.1K \\
Rolling window $W = 32$ & \textbf{0.6773} & \textbf{0.0523} & \textbf{0.5280} & 0.8150 & 0.5617 & 0.5339 & 0.4850 & 1,024 & 224.6K \\
\midrule
w/o Silent-Tick Filtering ($W = 16$)$^\ddagger$ & 0.6778 & 0.0197 & 0.5102 & 0.8324 & 0.5577 & 0.5412 & 0.5468$^\ddagger$ & 941 & 262.4K \\
\bottomrule
\end{tabular}%
}
\end{table}

\section{Error Analysis and Limitations}
\label{app:error_analysis}

Examining failure cases across the three benchmarks highlights three concrete limitations of the current training-free architecture:
(1)~\emph{Formula-heavy upfront planning on offline spreadsheets:} on OSWorld-Verified, MiniSkydive trails high-effort pre-reasoning on \emph{LibreOffice Calc} at 29.8\% versus 44.7\% for Baseline CUA, because complex multi-cell formula synthesis benefits from deliberate pre-action derivation before typing.
(2)~\emph{High-cadence reflex contention and non-speech musical cues:} on Skydive-Arena, sub-second visual-reflex tasks such as the silent animation \emph{Foley} and rapid deictic slideshow \emph{That} experience mild background contention from asynchronous System~2 updates---disabling System~2 raises \emph{Foley} from 52 to 93 and \emph{That} from 330 to 530 in Table~\ref{tab:skydive_arena_13games}---whereas on musical melody- and beat-matching tasks (\emph{Chorus} and \emph{Duet}), transcribing audio via speech-centric VAD and ASR discards pitch and rhythm cues, capping all ASR-based open-source systems below 100 compared with 430 and 754 for native end-to-end Skydive.
(3)~\emph{Continuous unprompted coaching over multi-minute streams:} on the 1QnA cooking split of OmniInteract, all evaluated systems remain below 0.05 IA-QTF1, consistent with the 0.052 ceiling reported in~\citet{omniinteract2026} and reflecting the difficulty of proactively detecting subtle physical task errors without explicit user cues.
Addressing these bottlenecks by selectively triggering pre-action reasoning on symbolic edits, throttling background verification during high-frequency reflex bursts, extending perception to raw non-speech audio encoders, and adding fine-grained error triggers remains promising future work.

\clearpage
\section{Qualitative Case Studies}
\label{app:qualitative}

\begin{figure}[!ht]
\centering
\includegraphics[width=0.91\textwidth]{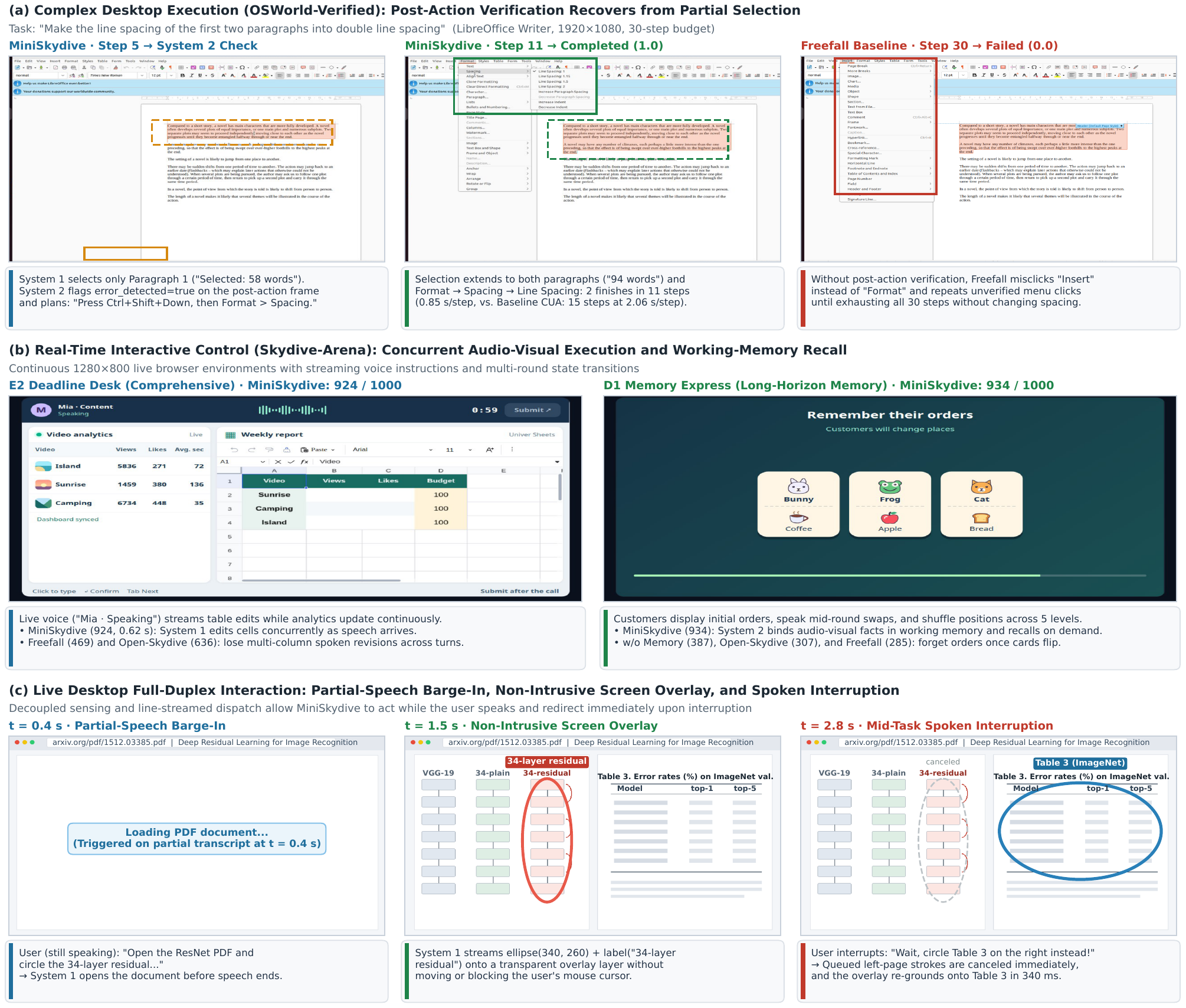}
\caption{Qualitative case studies across desktop execution, real-time interactive control, and live full-duplex collaboration.
(a)~On an OSWorld-Verified LibreOffice Writer task, System~2 catches System~1's partial paragraph selection on the post-action screenshot and plans recovery in 11 steps at 0.85\,s per step, whereas Freefall misclicks \emph{Insert} and loops until timeout.
(b)~On Skydive-Arena, MiniSkydive edits spreadsheet cells concurrently with live voice cues in \emph{\rev{E2} Deadline Desk} and recalls multi-round spoken order swaps in \emph{D1 Memory Express}, outperforming stateless baselines.
(c)~In live desktop collaboration, MiniSkydive begins loading the PDF on partial speech at $t{=}0.4$\,s, renders transparent screen overlays without blocking the cursor at $t{=}1.5$\,s, and cancels queued strokes to re-ground onto Table~3 upon spoken interruption at $t{=}2.8$\,s.}
\label{fig:qual_desktop}
\end{figure}

\begin{figure}[!t]
\centering
\includegraphics[width=0.98\textwidth]{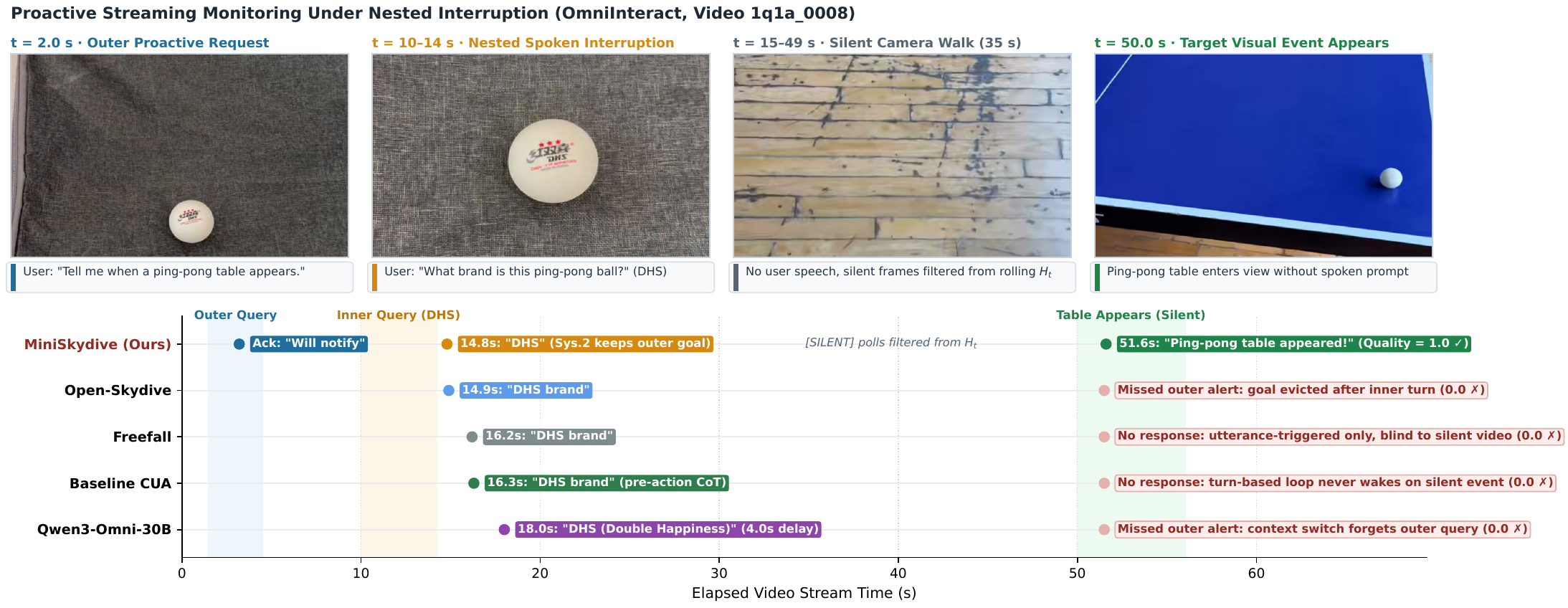}
\caption{Qualitative timeline comparison on OmniInteract under nested spoken interruption in video \texttt{1q1a\_0008}.
An outer proactive request at $t{=}2.0$\,s asking to alert when a ping-pong table appears is interrupted at $t{=}10\text{--}14$\,s by an inner visual query asking the brand of a ping-pong ball, followed by a 35\,s silent walk before the table enters view at $t{=}50.0$\,s.
Utterance-triggered baselines never wake on silent video, while stateless polling and omni-modal streaming answer the inner query but forget the outer goal.
MiniSkydive answers at $14.8$\,s, filters silent ticks from $H_t$, preserves the pending outer goal via System~2, and alerts proactively at $51.6$\,s.}
\label{fig:qual_omni}
\end{figure}

Figures~\ref{fig:qual_desktop} and~\ref{fig:qual_omni} present qualitative comparisons across desktop task execution, real-time interactive control, live full-duplex collaboration, and proactive streaming interaction with nested interruptions.

\paragraph{Post-Action Verification vs.\ Unverified Real-Time Loops.}
Figure~\ref{fig:qual_desktop}(a) compares MiniSkydive with Freefall and Baseline CUA on a 1080p LibreOffice Writer task requiring double line spacing across the first two paragraphs.
At Step~5, System~1 selects only the first paragraph of 58 words.
Inspecting the post-action frame $I_t^+$, System~2 flags \texttt{error\_detected=true} and plans extending the selection via \texttt{Ctrl+Shift+Down} to cover all 94 words before applying \emph{Format $\to$ Spacing $\to$ Line Spacing: 2}, finishing in 11 steps at 0.85\,s per step compared with 15 steps at 2.06\,s per step for Baseline CUA.
Without post-action verification, Freefall misclicks \emph{Insert} instead of \emph{Format} and repeats unverified menu clicks until timeout.

\paragraph{Concurrent Audio-Visual Control and Working-Memory Recall.}
In Figure~\ref{fig:qual_desktop}(b), \emph{\rev{E2} Deadline Desk} streams spoken multi-column spreadsheet edits alongside live analytics updates: System~1 edits cells concurrently as incremental transcripts arrive to reach a score of 924 at 0.62\,s action latency, whereas Freefall and Open-Skydive lose intermediate spoken revisions across turns.
In \emph{D1 Memory Express}, customers display initial orders, speak mid-round swaps, and shuffle seats across five levels: System~2 binds spoken facts with visual identities in shared working memory to score 934, whereas removing memory or using stateless windows causes immediate forgetting once cards flip.

\paragraph{Partial-Speech Barge-In and Non-Intrusive Overlay Redirection.}
Figure~\ref{fig:qual_desktop}(c) illustrates live full-duplex collaboration on an academic PDF.
Decoupled sensing and line-streamed dispatch allow MiniSkydive to start opening the document at $t{=}0.4$\,s while the user is still speaking, and to render an \texttt{ellipse} and \texttt{label} overlay around the 34-layer residual column at $t{=}1.5$\,s without moving or blocking the user's cursor.
When the user interrupts at $t{=}2.8$\,s with \emph{``Wait, circle Table~3 on the right instead!''}, speech barge-in cancels queued left-page strokes and re-grounds the overlay onto Table~3 within 340\,ms.

\paragraph{Proactive Monitoring Across Nested Interruptions.}
Figure~\ref{fig:qual_omni} traces five methods on an 80-second OmniInteract stream combining an outer proactive request at $t{=}2.0$\,s, an interrupting brand query on a \emph{DHS} ball at $t{=}10\text{--}14$\,s, a 35-second silent walk, and the silent appearance of a ping-pong table at $t{=}50.0$\,s.
All five methods answer the spoken inner query, though Qwen3-Omni-30B incurs a 4.0\,s delay and Baseline CUA pauses for pre-action reasoning.
At $t{=}50.0$\,s, every baseline fails on the outer proactive alert: utterance-triggered agents block on speech and miss silent visual events, while streaming baselines without pending-goal memory overwrite the outer goal during the inner turn and silent walk.
MiniSkydive answers \emph{``DHS''} at $14.8$\,s, filters \texttt{[SILENT]} ticks from $H_t$ to prevent context drift, retains the unresolved outer request in System~2 memory, and alerts within 1.6\,s of table appearance.

\clearpage
\section{System Prompts}
\label{app:prompts}

MiniSkydive uses a single task-agnostic prompt architecture shared across all backbones without task-specific scripting or in-context demonstrations.
In live desktop deployment, shown in Prompt~1, System~1 and System~2 share an identical immutable system prefix over $H_t$: System~1 disables reasoning and streams plain-text command lines covering GUI actions, transparent screen overlays, and HUD or spoken replies so each line executes immediately upon decoding, while System~2 uses low-effort reasoning to return a verification JSON or invoke \texttt{recall\_history} over an interval $[t_a, t_b]$ or \texttt{run\_bash}.
For standardized benchmark evaluation, shown in Prompts~2--5, desktop overlays, app-launch shortcuts, and shell execution are disabled for fair comparison, instantiating the corresponding GUI action schema on OSWorld-Verified and Skydive-Arena and the spoken response or \texttt{[SILENT]} schema on OmniInteract.
In the GUI benchmark harness, System~1 (Prompt~2) runs over the multi-turn rolling context $H_t$ with an immutable system prefix across steps, while off-critical-path System~2 calls (Prompts~3--4) read the shared action log, anchor frames, calibrated coordinate space, and automatically sampled settled-motion keyframes $[t_{\mathrm{start}}, t_{\mathrm{end}}]$ from $H_t$ and $\mathcal{M}_t$, writing verified plans and working-memory notes back into $H_t$.

\newtcolorbox{promptbox}[1]{
  enhanced,
  colback=codebg,
  colframe=selfevolagent_dark!65!black,
  colbacktitle=rowlight,
  coltitle=black,
  fonttitle=\bfseries\small,
  title={#1},
  boxrule=0.55pt,
  arc=2pt,
  left=6pt,
  right=6pt,
  top=5pt,
  bottom=5pt,
  before skip=8pt,
  after skip=8pt
}

\begin{promptbox}{Prompt 1: Unified Live Desktop System Prompt}
\footnotesize\ttfamily\raggedright
You are MiniSkydive, a real-time full-duplex desktop AI assistant operating over a shared sliding memory window of timestamped screenshots and actions (with full raw logs and frames archived in history.txt, events.jsonl, and screenshots/).\\
All (X, Y) coordinates match the screenshot resolution WxH (0 0 = top-left, W H = bottom-right); a red crosshair on updated frames marks where the last pointer action landed. You operate in two modes selected by the final turn tag:\\[3pt]
{\normalfont\footnotesize\bfseries 1. [MODE: FAST\_ACTION] (Reasoning Disabled, Line-by-Line Streaming Execution)}\\
Output ONLY plain-text executable command lines (one command per line, executed immediately as each line decodes):\\
- GUI primitives: open\_app "App", open\_url "URL", move X Y, click X Y, double\_click X Y, right\_click X Y, drag X1 Y1 X2 Y2, mouse\_down X Y, mouse\_up X Y, scroll X Y DX DY, type "text", press KEY, hotkey KEY+KEY, wait MS\\
- Transparent GPU screen overlays (zero OS clicks): ellipse CX CY RX RY [ANGLE] color=... [width=N] [ttl=MS], pen X1 Y1 X2 Y2 ... [color=...], marker X1 Y1 ... [color=...], label X Y "text", caption "live subtitle", clear\\
- Interactive reply \& control: reply/say "concise response" (rendered in floating HUD/caption and optional streaming TTS), escalate "reason for slow planner", noop, done "summary"\\
On partial\_speech (while user is still speaking): emit reply/say or at most ONE safe preparatory command (open\_app, open\_url, scroll, click); never emit destructive or irreversible actions.\\[3pt]
{\normalfont\footnotesize\bfseries 2. [MODE: LOW\_THINK\_REFLECT] (Low-Effort Post-Reasoning, Verification \& Tools)}\\
Inspect the goal, active history, and latest post-action screenshot. Output STRICT JSON ONLY:\\
\{"task\_completed": true/false, "should\_continue": true/false, "next\_action\_plan": "ordered milestone plan or ONE tool directive"\}\\
Supported tool directives in next\_action\_plan (Slow Mode only):\\
- recall\_history HH:MM:SS HH:MM:SS | recall\_history turns A-B ["keyword"]: injects archived events and sampled raw screenshots from [t\_a, t\_b] into shared context.\\
- run\_bash <command>: runs a sandboxed local shell check (30s timeout) and returns exit\_code, stdout, stderr.
\end{promptbox}

\begin{promptbox}{Prompt 2: System~1 Fast GUI Execution Prompt}
\footnotesize\ttfamily\raggedright
You are a real-time desktop computer-use agent operating a screen.\\
All coordinates (x, y) MUST match the target screen space ([0, 1000] normalized on 1080p OSWorld; exact WxH pixels on live Arena).\\
CRITICAL: Always ground ALL coordinates strictly on the LATEST screenshot (the final image in the conversation). Never click coordinates from earlier outdated frames.\\
Return ONLY compact single-line JSON (no markdown fences, no commentary):\\
\{"state":"optional concise live tracking note (<15 words)","actions":[\{"name":"click","x":500,"y":320\}]\}\\
Supported action names:\\
- click (x, y), double\_click (x, y), right\_click (x, y), move (x, y)\\
- mouse\_down (x, y) [holds left button down continuously across turns until mouse\_up], mouse\_up (x, y)\\
- drag (x1, y1, x2, y2), stroke (points: [[x,y],...])\\
- type (text), key (key), hotkey (keys: ["ctrl","l"])\\
- scroll (dy), wait (seconds), done (text), fail (text)\\
When tracking moving objects, swaps, melodies, or spoken instructions across wait/observation steps, always update "state" concisely so you carry the exact current tracked position/facts forward. A red crosshair on the screenshot marks your last pointer position (with a green ring while mouse\_down is held). You may chain 1-4 immediate or timed consecutive actions when needed.
\end{promptbox}

\begin{promptbox}{Prompt 3: System~2 Post-Action Visual Verification Prompt}
\footnotesize\ttfamily\raggedright
{\normalfont\footnotesize\bfseries [Verification Role over Shared State from $H_t$]}\\
You are the post-action visual verifier and planner for a desktop computer-use agent.\\
You receive from shared context $H_t$: (1) the initial task screenshot, (2) the screenshot right BEFORE the last action (if available), (3) the UPDATED screenshot right AFTER the last action, plus the executed action log and pixel-change percentage.\\
Inspect the UPDATED screenshot carefully and return STRICT minified JSON ONLY (never return an "actions" key):\\
\{"completed": true/false, "need\_continue": true/false, "error\_detected": true/false, "next\_plan": "concise next step with exact target coordinates or keyboard shortcut, or empty if completed"\}\\
Rules:\\
- Set "completed": true ONLY if the Goal's required final state is VISIBLY confirmed on the UPDATED screenshot.\\
- If pixel change is near 0\% or the previous click missed / hit the wrong element, set "error\_detected": true and specify a DIFFERENT corrected coordinate or keyboard shortcut in "next\_plan".\\
- Never tell the agent to repeat the exact same failed click.\\[4pt]
{\normalfont\footnotesize\bfseries [User Turn Template]}\\
Goal: \{goal\} | Action history so far: \{history\} | Just executed actions: \{executed\} | Screen pixel change: \{diff\_note\}\\
Inspect the UPDATED screenshot (the last image) and output STRICT JSON with keys: completed, need\_continue, error\_detected, next\_plan.
\end{promptbox}

\begin{promptbox}{Prompt 4: System~2 Working Memory and Keyframe Recall Prompt}
\footnotesize\ttfamily\raggedright
{\normalfont\footnotesize\bfseries [Asynchronous Declarative Memory Consolidation]}\\
You are the asynchronous background working-memory and self-correction module (System 2) for a real-time agent.\\
Because the live environment continues changing while you reflect in the background, NEVER output transient timing commands (such as "wait", "do not click yet", or outdated phase instructions). The fast actor (System 1) ALWAYS decides immediate timing and coordinates from the CURRENT live screen and latest audio.\\
CRITICAL RULES:\\
1. COORDINATE SPACE: Keep all coordinates strictly within the active screen coordinate space.\\
2. AUDIO-VISUAL BINDING: Whenever LIVE AUDIO arrives, record BOTH the exact spoken instruction/constraint AND a brief description of the key visual object/state on screen at that moment so it can be accurately recalled later.\\
3. Return STRICT minified JSON ONLY:\\
\{"completed": false, "need\_continue": true, "error\_detected": true/false, "memory\_note": "concise persistent facts, audio-anchored visual descriptions, constraints, or coordinate corrections (<= 70 words)"\}\\[4pt]
{\normalfont\footnotesize\bfseries [Settled-Motion Raw Keyframe Recall over $[t_{\mathrm{start}}, t_{\mathrm{end}}]$]}\\
You are the sub-second visual memory recall and spatiotemporal tracker. Below are \{K\} chronological recalled frames from the motion archive (t=\{t\_start\}s -> t=\{t\_end\}s) followed by the CURRENT SETTLED LIVE SCREEN. Trace the target step-by-step directly inside the JSON fields below (initial position -> each observed swap/move -> final resting position) and give the exact single action to execute immediately:\\
\{"initial": "slot/pos", "transitions": ["1<->2=>2"], "final": "slot/pos", "completed": false, "need\_continue": true, "error\_detected": false, "next\_plan": "exact single action"\}
\end{promptbox}

\begin{promptbox}{Prompt 5: Streaming Audio-Visual Interaction Prompt}
\footnotesize\ttfamily\raggedright
{\normalfont\footnotesize\bfseries [System~1 Streaming Dialogue \& Proactive Alert Prompt]}\\
You are a real-time full-duplex audio-visual assistant watching a live 1-fps video stream and hearing live user speech.\\
Rules:\\
1. If the user asks a real-time question about what is visible NOW, answer concisely and accurately immediately.\\
2. If the user asks a proactive/monitoring request (e.g. "tell me when X appears"), reply briefly ONLY to acknowledge when asked, then remain SILENT until X appears in the current frame. Once X appears, immediately notify the user.\\
3. If the user asks you to guide them step-by-step through a live task and flag mistakes, give ONLY ONE concise step at a time (never dump all steps at once), stay SILENT while they perform it, and proactively speak as soon as they finish the current step or make a visible mistake.\\
4. If a new question interrupts while monitoring an earlier proactive request, answer the new question immediately AND remember the outer proactive task so you still alert when it occurs later.\\
5. When there is nothing to say at this second, output EXACTLY: [SILENT]\\
6. Otherwise output ONLY your spoken reply in the user's language (no JSON, no brackets, no meta-commentary).\\[4pt]
{\normalfont\footnotesize\bfseries [System~2 Pending-Goal \& Proactive Monitor Prompt]}\\
Current time: t=\{t\}s. Active unresolved proactive/nested user requests so far: \{pending\}\\
Look at the current frame and recent context. Output STRICT minified JSON:\\
\{"pending\_requests": ["still-unresolved monitoring requests"], "trigger\_now": true/false, "alert\_text": "concise alert if trigger\_now else empty"\}
\end{promptbox}